\documentclass[journal]{IEEEtran}
\usepackage{amsmath,amsfonts,amssymb}
\usepackage{algorithmic}
\usepackage{algorithm}
\usepackage{array}
\usepackage[caption=false,font=normalsize,labelfont=sf,textfont=sf]{subfig}
\usepackage{textcomp}
\usepackage{stfloats}
\usepackage{url}
\usepackage{verbatim}
\usepackage{graphicx}
\usepackage{booktabs}
\usepackage{cite}
\usepackage{multirow}
\usepackage[colorlinks=true,linkcolor=blue,citecolor=blue,urlcolor=blue,bookmarks=false,pdfstartview={}]{hyperref}
\makeatletter\@ifpackageloaded{hyperref}{\usepackage[all]{hypcap}}{}\makeatother
\providecommand{\phantomsection}{}
\begin{document}

\title{PokeVIO: 1-bit Deep Patch-based Fully Differentiable \\ Visual-Inertial Odometry}

\author{Kaijie~Yin\textsuperscript{1,2},
Yuantai~Zhang\textsuperscript{2}, and
Xingxing~Zuo\textsuperscript{2,*}%
\thanks{This work has been submitted to the IEEE for possible publication.
Copyright may be transferred without notice, after which this version may no
longer be accessible.}%
\thanks{\textsuperscript{1}The University of Tokyo, Japan.}%
\thanks{\textsuperscript{2}Mohamed bin Zayed University of Artificial
Intelligence (MBZUAI), UAE.}%
\thanks{\textsuperscript{*}Corresponding author: Xingxing Zuo
(e-mail: xingxing.zuo@mbzuai.ac.ae).}
}

\markboth{Journal of \LaTeX\ Class Files,~Vol.~14, No.~8, August~2021}%
{Shell \MakeLowercase{\textit{et al.}}: A Sample Article Using IEEEtran.cls for IEEE Journals}
\maketitle

\begin{abstract}
Learning-based visual-inertial odometry (VIO) achieves high accuracy, but its neural visual front-end is costly for resource-constrained platforms. Binary neural networks can reduce this cost with 1-bit weights, activations, and bitwise operations. However, naive binarization loses visual information and leaves the match confidences poorly adjusted to the inertial constraints, causing scale drift. We first build a fully differentiable patch-based VIO that couples learned visual and inertial front-ends through a visual-inertial bundle adjustment (BA). On top of it, we propose PokeVIO, the first monocular VIO framework with a 1-bit visual front-end. A hierarchical binary residual block preserves visual information through learnable real-valued bypasses at the convolution and block levels. A confidence calibration head uses visual and inertial cues to rescale the weight of all visual matches before each BA update. PokeVIO is trained in two stages with a training-only real-valued teacher. PokeVIO achieves accuracy comparable to real-valued learning-based VIO methods at 16\,Hz on an NVIDIA Jetson Orin, 4.0\(\times\) faster than its real-valued counterpart with 4.5\(\times\) lower energy per frame. Code will be made available on our project page: \href{https://kaijieyin.github.io/PokeVIO-page/}{page URL}.
\end{abstract}


\section{Introduction}
\label{sec: intro}
\IEEEPARstart{V}{isual-inertial} odometry (VIO) is widely used in robotic applications such as exploration~\cite{Zhang2024FALCONFA, Placed2023SurveyActive}, navigation~\cite{Zhou2020RAPTORRA}, autonomous driving~\cite{doi:10.1177/0278364919853361}, and augmented and virtual reality~\cite{pan2023aria}. By leveraging complementary visual and inertial sensor information, it provides more accurate and robust trajectory estimates than either visual or inertial odometry alone.
Traditional VIO methods~\cite{Mourikis2007MultiStateConstraint, leutenegger2013keyframe, qin2018vins, Geneva2020OpenVINSAR, campos2021orb, Stumberg2022DMVIODelayed, vanGoor2023EqVIO, Peng2025sqrtmathbfR} are built from hand-crafted modules, including visual front-ends based on optical flow~\cite{Lucas1981Iterative} or feature extraction~\cite{MurArtal2015ORBSLAM}, explicit kinematic propagation~\cite{Forster2015IMUPreintegration}, and state estimators based on filtering~\cite{Mourikis2007MultiStateConstraint} or nonlinear optimization~\cite{Agarwal2023Ceres, Kaess2012iSAM2}. This design is widely used in many robotic systems~\cite{Huang2019VisualInertialNavigation, Ning2026DoesRobust}. However, these hand-crafted modules involve many parameters that need to be tuned case by case for different environments, sensor configurations, and motion patterns. Hand-tuned noise parameters likewise set the balance between visual and inertial constraints. Even with careful tuning, their performance can drop severely in perceptually degraded scenarios, such as heavy blur, rapid motion, or weak texture~\cite{ Zhao2025ResilientOdometry}.
Moreover, IMU measurements of metric linear acceleration and angular velocity are affected by noise and time-varying biases, whose temporal evolution may not be adequately captured by the conventional random-walk model. When visual constraints are weak, and the estimate is dominated by inertial measurements, errors that accumulate from integrating biased IMU measurements can contribute to scale drift. 

\begin{figure}
\centering
\includegraphics[width=3.5in, keepaspectratio]{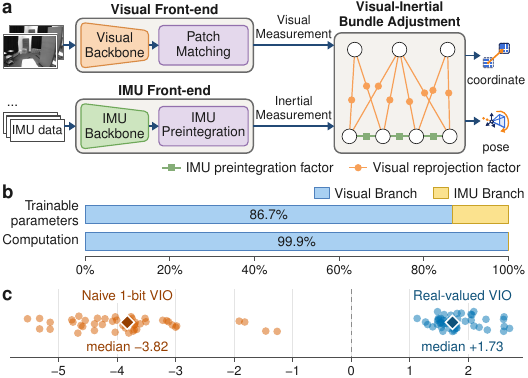}
\caption{%
(a) Our real-valued, differentiable patch-based VIO, the base system of PokeVIO.
(b) Shares of trainable parameters and computation of its visual and IMU front-ends.
(c) Base-10 log-ratio $r_{\mathrm{sc}}$ of the visual to the inertial scale-constraint strength
(Section~\ref{sec: analysis}), one value per bundle adjustment window, for this real-valued system and its naive 1-bit counterpart on the EuRoC MH\_02 sequence~\cite{burri2016euroc}. It compares how much the visual and inertial residuals change when the trajectory scale of a window changes slightly while the keyframes older than the window stay fixed. Positive values mean that the visual constraints react more strongly to this scale change, and negative values mean that the inertial constraints do.
}
\label{img: ratiobalance}
\end{figure}

With the development of deep learning, learning-based methods have been introduced to improve VIO performance~\cite{clark2017vinet, Han2019DeepVIOSD, Park2024ULVIOUV}. End-to-end approaches~\cite{almalioglu2022selfvio} directly estimate camera motion from visual and inertial data, but often generalize poorly to unseen environments~\cite{Ning2026DoesRobust} and may still underperform well-designed traditional systems. Therefore, some VIO frameworks replace hand-crafted modules with learned counterparts while retaining geometric optimization~\cite{pan2024adaptive, Zhou2024DBAFusionTI, peng2024dvi}, achieving promising accuracy and robustness~\cite{Pan_2026_CVPR}. Some fuse a pretrained visual network with inertial factors in a separate, non-differentiable factor graph~\cite{Zhou2024DBAFusionTI}. Others place inertial factors inside a differentiable optimizer, but rely on dense correspondence~\cite{peng2024dvi} or learn only the IMU biases~\cite{pan2024adaptive}.

In this work, we first build a differentiable patch-based monocular VIO (Fig.~\ref{img: ratiobalance}(a)) on top of DPVO~\cite{teed2023deep}. We propose a tightly coupled visual-inertial BA that jointly optimizes keyframe poses, velocities, IMU biases, and patch inverse depths. Instead of learning only the IMU biases~\cite{pan2024adaptive}, a learning-based IMU network~\cite{Qiu2023AirIMULU} corrects the raw inertial measurements, which enter the BA through differentiable preintegration. The predicted visual confidences and the preintegration covariances set the balance between the visual and inertial constraints in the BA. Every module between the sensor inputs and the estimated states admits gradient propagation.
However, the visual front-end of such systems remains costly for resource-constrained platforms. As shown in Fig.~\ref{img: ratiobalance}(b), in our real-valued VIO, the visual front-end accounts for about 87\% of the trainable parameters and more than 99\% of the computation (Table~\ref{tab:eff-complexity}). We therefore compress only the visual front-end and keep the lightweight IMU network real-valued.

Existing model compression techniques mainly include pruning~\cite{He2017ChannelPF}, knowledge distillation~\cite{Hinton2015DistillingTK}, quantization~\cite{Gupta2015DeepLW}, and compact network design~\cite{Howard2017MobileNetsEC}. Among these approaches, quantization is widely used because it reduces model storage and potentially computational cost by representing weights and/or activations with low-bit values, and can be combined with other compression techniques easily.
Binarization is the extreme of quantization, using only one bit to represent both weights and activations~\cite{Courbariaux2016BinarizedNN} and replacing arithmetic operations with efficient bitwise operations, XNOR and PopCount, achieving up to \(32\times\) memory compression and \(58\times\) computational savings theoretically~\cite{Rastegari2016XNORNetIC}. These advantages make binary neural networks (BNNs) attractive for efficient VIO systems. However, directly applying existing binarization methods to the visual front-end and jointly optimizing its outputs with real-valued IMU constraints can severely degrade VIO performance. We find that binarization causes two separate problems: it weakens the visual constraints in the VIO optimization, and it degrades the representation of the features that the front-end extracts.

\begin{figure}
\centering
\includegraphics[width=3.5in, keepaspectratio]{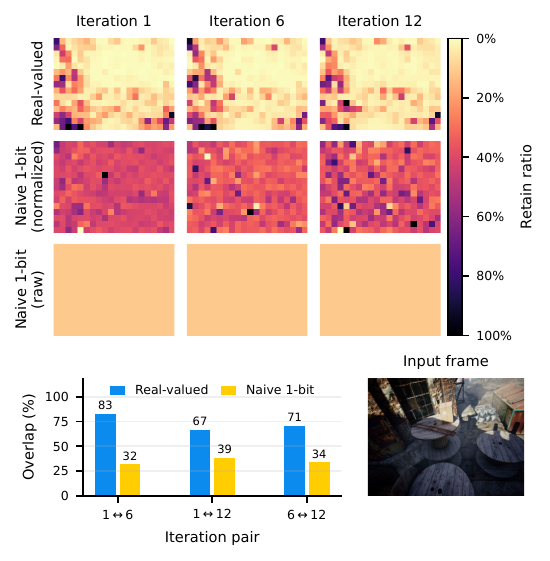}
\caption{%
Visualization of task-relevant information retained across the input space by the real-valued visual front-end~\cite{teed2023deep} and its naive 1-bit counterpart on the TartanAir~\cite{wang2020tartanair} dataset. We treat the visual front-end's recurrent updates as pseudo-layers. The second and third rows show independently normalized and raw 1-bit entropy maps, respectively. Darker pixel blocks have lower entropy and retain more information. Bottom left: overlap of entropy map between iterations; bottom right: input frame. The naive 1-bit model exhibits substantially lower overlap across iterations than the real-valued model.
}
\label{img: tartanairkp}
\end{figure}

The first problem lies in the imbalance between the visual and inertial constraints in the VIO optimization.
Unlike in general vision tasks, where binarization typically costs a modest amount of accuracy, the binarized VIO suffers severe scale drift or even scale collapse. In VIO, the scale of the trajectory and scene is not measured directly; it is held in place by the visual and inertial constraints that the BA optimizes jointly. To diagnose scale drift and collapse, we therefore analyze which type of constraint resists a scale change more strongly. In each BA window, we apply the same scale change to its keyframe positions, velocities, and patch depths, and measure the change in weighted visual and inertial residuals. The larger the change, the more strongly that constraint type resists the scale change. We call the squared norm of this change its scale-constraint strength, and $r_{\mathrm{sc}}$ is the log-ratio of the visual to the inertial strength (Section~\ref{sec: analysis}). As shown in Fig.~\ref{img: ratiobalance}(c), the median $r_{\mathrm{sc}}$ is positive for our real-valued VIO, meaning that its visual constraints resist the scale change more strongly than its inertial ones. For its naive 1-bit counterpart, in which only the visual front-end is binarized, the median is negative, and the inertial constraints resist the scale change more strongly. Binarization of the visual front-end thus weakens the visual constraints until the scale is held mainly by the inertial ones. Over a short window, however, the inertial constraints determine scale only through noisy, bias-affected accelerations, so without visual support, scale errors go uncorrected and accumulate into drift or even collapse.

The second problem lies in the front-end network: binarization reduces the representational capacity of the visual features. To examine it, we use Quantifying Knowledge Points~\cite{zhang2022quantifying}, an information-bottleneck (IB)~\cite{tishby2015deep} based method that measures how much task-relevant information each network layer retains. For each pixel block of the input, it finds the largest perturbation that leaves the layer's features nearly unchanged; the entropy of this perturbation is low for blocks whose information the layer retains and high for blocks whose information it discards. We treat the recurrent updates of our visual front-end as pseudo-layers and compare its real-valued and naive 1-bit versions.
As shown in Fig.~\ref{img: tartanairkp}, the real-valued front-end forms selective and relatively stable information-retention regions across recurrent iterations. In contrast, the raw entropy of the 1-bit front-end varies so little that the variation is barely visible on the color range of the real-valued maps, and its entropy maps overlap much less across iterations. Under the same objective, the signal that separates important regions from unimportant ones nearly vanishes in the 1-bit model, and its selection of task-relevant regions is much less stable across iterations. These results suggest that aggressive binarization restricts the representation space.

To address these challenges, we propose PokeVIO\footnote{Poke is pronounced similarly to the syllable of ``pocket.'' PokeHRB and Pokemon stand for Pocket Hierarchical Residual Block and Pocket Monster.}, the first monocular VIO framework with a 1-bit visual front-end (Fig.~\ref{img: framework}). For representation degradation, we introduce a hierarchical binary residual block (PokeHRB), which preserves visual information through learnably scaled real-valued bypasses. A first training stage supervises the 1-bit front-end with a real-valued teacher, on both its predicted match locations and the resulting displacements of the patch projections by the differentiable BA. For weakened visual constraints, we add a lightweight confidence calibration head that uses, for each visual factor, visual cues from the 1-bit front-end and inertial cues from the IMU preintegration to adjust the visual confidences before the visual-inertial BA; a second training stage distills the magnitude of the teacher's confidences into it. The teacher is used only during training and adds no inference overhead.
Our contributions are as follows:

\begin{itemize}

\item[$\bullet$] We show that binarizing the visual front-end of a VIO system causes two separate problems: it weakens the visual constraints that hold the scale in BA, and it reduces the representational capacity of the front-end features.

\item[$\bullet$] We build a differentiable patch-based monocular VIO that extends the differentiable BA of DPVO to a tightly coupled visual-inertial BA and connects a learning-based IMU network to it through differentiable preintegration.

\item[$\bullet$] Building on it, we propose \textbf{PokeVIO}, the first patch-based monocular VIO framework with a 1-bit visual front-end. It addresses representation degradation with a binary residual block that has learnably scaled real-valued bypasses, and the weakened visual constraints with a lightweight confidence calibration head. A two-stage training scheme optimizes the two in turn.

\item[$\bullet$] PokeVIO consistently outperforms a naive binarization built from existing BNN methods and matches the accuracy of several real-valued VIO systems, while running at 16\,Hz on an NVIDIA Jetson Orin, 4.0$\times$ faster than its original real-valued counterpart with 4.5$\times$ lower energy per frame.

\end{itemize}

\section{Related Work}

\subsection{Traditional VIO}

Over the past decades, VIO has remained an active topic in the SLAM community. By combining complementary visual and inertial measurements, VIO generally provides more robust state estimation than visual odometry (VO) across diverse environments and can recover metric scale in monocular settings.
Traditional VIO methods broadly fall into filtering-based and optimization-based approaches, both of which mainly tightly couple visual and inertial constraints. Filtering-based methods, such as MSCKF~\cite{Mourikis2007MultiStateConstraint} and ROVIO~\cite{bloesch2015robust}, use extended Kalman filters to propagate and update the system state. In contrast, optimization-based methods~\cite{leutenegger2013keyframe, qin2025general}, popularized by VINS-Mono~\cite{qin2018vins} and further advanced by systems such as ORB-SLAM3~\cite{campos2021orb}, perform nonlinear visual-inertial optimization for state estimation and generally achieve more accurate pose tracking. However, these systems often require considerable computation, limiting deployment on resource-constrained platforms. This motivates the development of more efficient VIO systems~\cite{Peng2025QVIO2Quantized, Ge2024PIPOSLAMLightweight} that preserve the benefits of tightly coupled visual-inertial estimation.

\subsection{Learning-based VO and VIO}

In recent years, learning-based VO and VIO methods have been widely studied~\cite{zuo2021codevio, qiu2025mac}. End-to-end systems, such as VINet~\cite{clark2017vinet} and BotVIO~\cite{wei2025botvio}, directly regress ego-motion from raw sensor inputs. Although these methods achieve competitive results on several benchmarks, end-to-end learning-based VO and VIO systems still generally lag behind well-designed traditional methods in accuracy. In particular, accurate pose estimation remains challenging under complex motion.

To address these limitations, several works combine learning-based components with classical estimation modules~\cite{xu2025airslam, Li_2026_CVPR}. DROID-SLAM~\cite{teed2021droid} and DPVO~\cite{teed2023deep} combine iterative visual correspondence refinement with differentiable bundle adjustment and achieve strong performance across multiple datasets. iSLAM~\cite{fu2024islam} integrates learning-based VO with graph optimization and further improves performance through self-supervised learning. Adaptive VIO~\cite{pan2024adaptive} integrates learned patch correspondences and IMU bias estimation into a differentiable visual-inertial bundle adjustment framework, enabling online adaptation through self-supervised feedback from the optimized states. DVI-SLAM~\cite{peng2024dvi} fuses dense visual correspondences and IMU factors in a differentiable optimizer. 

These methods show the effectiveness of combining learned visual factors with differentiable visual-inertial optimization. However, their learned visual front-ends still require considerable computation for visual feature extraction and correspondence estimation. Lightweight designs for this type of task remain largely unexplored.

\subsection{Binary Neural Networks}

BNNs enable substantial reductions in memory usage and computation, but usually suffer a clear accuracy drop compared with real-valued networks. To alleviate it, existing works introduce scaling factors (different from the metric scale) for binary weights and activations~\cite{Rastegari2016XNORNetIC}, preserve real-valued information through identity shortcuts~\cite{birealnet}, and adopt learnable activation thresholds and RPReLU to better adapt binary representations to different feature distributions~\cite{reactnet}. More recent studies further improve the representation capability of BNNs for complex visual architectures, including Vision Transformers~\cite{gao2025bhvit}.

Despite this progress, most BNN methods are developed and evaluated mainly on image classification. Their use in downstream geometric perception tasks remains much less explored~\cite{BinaryDADnet, pathfinder}. In particular, directly binarizing the visual front-end of VIO introduces challenges beyond representation degradation. The binary visual predictions and their confidence are further coupled with real-valued inertial constraints through nonlinear state estimation, making quantization errors directly affect visual-inertial fusion. To the best of our knowledge, existing studies have not investigated this interaction in tightly coupled VIO.

Our work addresses this problem by introducing a 1-bit visual front-end into a hybrid visual-inertial framework. We improve the binary representation with a training-only auxiliary objective and further calibrate the visual confidence before the visual-inertial BA. In this way, PokeVIO targets both the representation degradation caused by binarization and the resulting imbalance between visual and inertial constraints, while preserving the efficiency benefits of 1-bit computation.

\section{Preliminary}

\subsection{Notation and State Definition}
\label{sec:notation}

We consider a monocular visual-inertial system whose camera intrinsics and camera-IMU extrinsics are calibrated in advance. The gravity direction is obtained following typical visual-inertial initialization~\cite{campos2021orb}. All of them remain fixed during estimation. A sliding-window estimator jointly optimizes the states of keyframes and the inverse depths of visual patches.
For two frames $\{A\}$ and $\{B\}$, the rotation matrix ${}^{A}_{B}\mathbf{R}\in \mathrm{SO}(3)$ and the corresponding unit quaternion ${}^{A}_{B}\mathbf{q}$ rotate vectors from $\{B\}$ to $\{A\}$, and ${}^{A}\mathbf{p}_{B}\in\mathbb{R}^{3}$ is the position of the origin of $\{B\}$ expressed in $\{A\}$.

Let $\{G\}$ be the fixed, gravity-aligned global frame, and $\{I_i\}$ and $\{C_i\}$ the IMU and camera frames of keyframe $i$. The extrinsics $({}^{I}_{C}\mathbf{R},{}^{I}\mathbf{p}_{C})$ relate the camera and IMU frames, so camera poses are derived from the IMU states.

The state estimated by the BA and the IMU state of keyframe $i$ are
\begin{equation}
\begin{aligned}
\mathbf{x}&=
\begin{bmatrix}
\mathbf{x}_{I_1}^{\top} & \cdots & \mathbf{x}_{I_N}^{\top} & \rho_1 & \cdots & \rho_M
\end{bmatrix}^{\top},\\
\mathbf{x}_{I_i}&=
\begin{bmatrix}
{}^{G}_{I_i}\mathbf{q}^{\top} & {}^{G}\mathbf{p}_{I_i}^{\top} & {}^{G}\mathbf{v}_{I_i}^{\top} & \mathbf{b}_{\omega_i}^{\top} & \mathbf{b}_{a_i}^{\top}
\end{bmatrix}^{\top},
\end{aligned}
\label{eq:vi_state}
\end{equation}
where $N$ and $M$ are the numbers of keyframes and patches in the sliding window, $\rho_m$ is the inverse depth of patch $m$ (Section~\ref{sec:dpvo}), and $\mathbf{x}_{I_i}$ consists of the orientation ${}^{G}_{I_i}\mathbf{q}$, position ${}^{G}\mathbf{p}_{I_i}$, and velocity ${}^{G}\mathbf{v}_{I_i}$ in the global frame and the gyroscope and accelerometer biases $\mathbf{b}_{\omega_i},\mathbf{b}_{a_i}\in\mathbb{R}^{3}$. Keyframes older than the window have fixed poses but still take part in visual factors.

We use $\widehat{\cdot}$ to denote the current estimate and the prefix $\delta$ to denote a local perturbation. The BA updates $\mathbf{x}$ through its minimal perturbation
\begin{equation}
\begin{aligned}
\delta\mathbf{x}&=
\begin{bmatrix}
\delta\mathbf{x}_{I_1}^{\top} & \cdots & \delta\mathbf{x}_{I_N}^{\top} & \delta\rho_1 & \cdots & \delta\rho_M
\end{bmatrix}^{\top},\\
\delta\mathbf{x}_{I_i}&=
\begin{bmatrix}
\delta\boldsymbol{\theta}_i^{\top} & {}^{G}\delta\mathbf{p}_{I_i}^{\top} & {}^{G}\delta\mathbf{v}_{I_i}^{\top} & \delta\mathbf{b}_{\omega_i}^{\top} & \delta\mathbf{b}_{a_i}^{\top}
\end{bmatrix}^{\top}\in\mathbb{R}^{15},
\end{aligned}
\label{eq:perturbation}
\end{equation}
where $\delta\boldsymbol{\theta}_i\in\mathbb{R}^{3}$ is the orientation perturbation expressed in $\{I_i\}$, so that $\delta\mathbf{x}\in\mathbb{R}^{15N+M}$. 
The state is updated as

\begin{equation}
\widehat{\mathbf{x}}^{+}\leftarrow\widehat{\mathbf{x}}\boxplus\delta\mathbf{x},\qquad
{}^{G}_{I_i}\widehat{\mathbf{R}}^{+}\leftarrow
{}^{G}_{I_i}\widehat{\mathbf{R}}\exp([\delta\boldsymbol{\theta}_i]_\times),
\label{eq:state_retraction}
\end{equation}

where $\boxplus$ applies the rotational update on the right and updates all other components additively, $\exp(\cdot)$ denotes the matrix exponential, and $[\cdot]_\times$ maps a 3D vector to its skew-symmetric matrix.

\subsection{Deep Patch-based Visual Odometry}
\label{sec:dpvo}

DPVO~\cite{teed2023deep} tracks sparse image patches across keyframes with a recurrent update operator and estimates camera poses and patch inverse depths via differentiable BA.

A matching-feature encoder and a context encoder process each keyframe once, and the features of randomly sampled patches are cropped from the two feature maps. Each patch $m$ is a small image region of its source keyframe $a(m)$, and its pixels share a single inverse depth $\rho_m$ along the optical axis of $\{C_{a(m)}\}$. Its center is back-projected as
\begin{equation}
{}^{C_{a(m)}}\mathbf{p}_{m}=\rho_m^{-1}\,\mathbf{K}^{-1}\bar{\mathbf{u}}_m,
\label{eq:inverse_depth}
\end{equation}
where ${}^{C_{a(m)}}\mathbf{p}_{m}$ is the patch center in the source camera frame, $\bar{\mathbf{u}}_m$ is its homogeneous pixel coordinate in the source image, and $\mathbf{K}$ denotes the camera intrinsic matrix.
Each patch is connected to all keyframes within a fixed number of frames of its source keyframe. A connection $e=(m,n)$ between patch $m$ and a target keyframe $n$ is a visual factor, or simply a factor, and $\mathcal{E}$ is the set of factors in the current window. For factor $e$, the patch center projects into keyframe $n$ as
\begin{equation}
\mathbf{u}_e=\pi\!\left(\mathbf{K}\left({}^{C_n}_{C_{a(m)}}\mathbf{R}\,{}^{C_{a(m)}}\mathbf{p}_{m}+{}^{C_n}\mathbf{p}_{C_{a(m)}}\right)\right),
\label{eq:patch_projection}
\end{equation}
where $\mathbf{u}_e\in\mathbb{R}^{2}$ is this projection, ${}^{C_n}_{C_{a(m)}}\mathbf{R}$ and ${}^{C_n}\mathbf{p}_{C_{a(m)}}$ are the rotation and translation from the source to the target camera frame, and $\pi(\cdot)$ is the perspective division.

The update operator keeps a hidden state for every factor. At each recurrent update, we first compute the correlation for every factor, i.e., the inner products between the matching feature of each patch pixel and those of the target keyframe on a $7\times7$ grid around the pixel's current projection, at two feature resolutions. The update operator combines this correlation with the context features and the hidden state, exchanges information among the factors of the same patch and among the factors that connect the same pair of source and target keyframes, and updates the hidden state. It then predicts for every factor a flow revision $\boldsymbol{\Delta}_e\in\mathbb{R}^{2}$, which is a 2D correction to the current projection $\widehat{\mathbf{u}}_e$, and a confidence $\mathbf{w}_e\in(0,1)^{2}$ with one component for each image coordinate. The corrected projection $\mathbf{y}_e=\widehat{\mathbf{u}}_e+\boldsymbol{\Delta}_e$ is the predicted match location of the factor. We refer to the two encoders and the update operator together as the visual front-end.

After each recurrent update, the BA refines the camera poses and the patch inverse depths by minimizing the cost
\begin{equation}
Q_{\mathrm{vis}}(\mathbf{x})=\frac{1}{2}\sum_{e\in\mathcal{E}}\mathbf{r}_e(\mathbf{x})^{\top}\operatorname{diag}(\mathbf{w}_e)\,\mathbf{r}_e(\mathbf{x}),
\label{eq:visual_cost}
\end{equation}
where $\mathbf{r}_e(\mathbf{x}) = \mathbf{u}_e(\mathbf{x}) - \mathbf{y}_e$ is the visual residual of factor $e$ and $\mathrm{diag}(\mathbf{w}_e)$ is the diagonal matrix of its confidence. The refined estimates give the projections for the next update.

Because the BA is differentiable, the whole pipeline is trained end-to-end with a task loss $\mathcal{L}_{\mathrm{task}}$, which combines a pose loss on the estimated camera poses and a flow loss on the patch projections, both computed against the ground truth. The confidences receive no direct supervision and are learned through the BA. As a monocular visual-only method, DPVO recovers the trajectory only up to an unknown global scale.

\subsection{Binary Neural Networks}
\label{sec: BNNs}

\begin{figure}[t]
\centering
\includegraphics[width=3.5in, keepaspectratio]{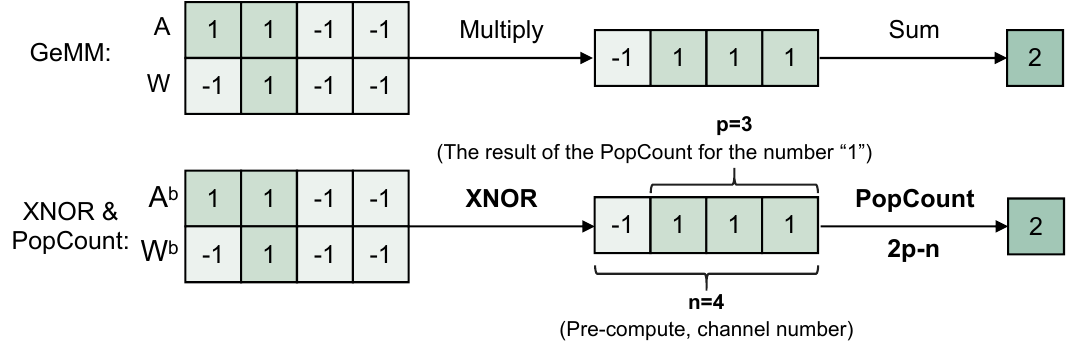}
\caption{The inner product of two binary vectors can be efficiently computed using XNOR and PopCount, without general matrix multiplication (GeMM). After the XNOR operation, let $p$ be the number of matched bits (PopCount result) and $n$ the vector length; the remaining $n-p$ bits are unmatched, so the inner product equals $p-(n-p)=2p-n$.
}
\label{img: xnorpopcount}
\end{figure}

Let $W_j$ and $A_j$ be the real-valued weights and input activations of the $j$-th layer, and $\phi(\cdot)$ its nonlinear activation function, such as ReLU. BNNs binarize $W_j$ and $A_j$ with the sign function.
Since the sign function is non-differentiable, backpropagation commonly uses the Straight-Through Estimator (STE)~\cite{Bengio2013STE} or its variants.
To reduce quantization errors, BNNs introduce channel-wise scaling factors $\kappa_{\mathrm w, j}$ and $\kappa_{\mathrm a, j}$ for the weights and activations, respectively~\cite{Rastegari2016XNORNetIC}.
We also use a learnable activation threshold $\beta_j$~\cite{reactnet} and denote the output scaling factor by $\kappa_j = \kappa_{\mathrm a, j}\odot\kappa_{\mathrm w, j}$, where $\odot$ is elementwise multiplication with broadcasting~\cite{Bulat2019XNORNetIB}.

For the binarized activations $A_j^{\mathrm b}$, we apply the sign function in the forward pass and a variant~\cite{birealnet} of STE in the backward pass. Let $U_j = (A_j-\beta_j)/\kappa_{\mathrm{a},j}$; then
\begin{equation}
\label{eq:bi-act}
\begin{aligned}
	\mathrm{Forward}:A_{j}^{\mathrm{b}}&=\mathrm{sign(}U_j),\\
	\mathrm{Backward}:\frac{\partial \mathcal{L}}{\partial A_j}&\approx \frac{1}{\kappa _{\mathrm{a},j}}\left( \frac{\partial \mathcal{L}}{\partial A_{j}^{\mathrm{b}}}\odot g(U_j) \right) ,\\
\end{aligned}
\end{equation}
with training loss $\mathcal L$ and surrogate derivative
\begin{equation}
\label{eq:surrogate-gradient}
g(u)=\begin{cases}
	2+2u,&		-1\le u<0,\\
	2-2u,&		0\le u<1,\\
	0,&		\mathrm{otherwise},\\
\end{cases}
\end{equation}
where $u$ denotes an element of $U_j$. The piecewise function and its conditions are applied elementwise. The gradients of $\kappa_{\mathrm a,j}$ and $\beta_j$ are obtained by backpropagating through $U_j$ and using $g(U_j)$ as the surrogate derivative of the sign function.
The binarized weights $W_j^{\mathrm b}$ are computed as follows:
\begin{equation}
\label{eq:bi-weight}
\begin{aligned}
	\mathrm{Forward}:W_{j}^{\mathrm{b}}&=\mathrm{sign(}W_j),\\
	\mathrm{Backward}:\frac{\partial \mathcal{L}}{\partial W_j}&\approx \frac{\partial \mathcal{L}}{\partial W_{j}^{\mathrm{b}}}\odot \mu _j, \mu _j=\mathbb{I} \left( \left| W_j \right|\le 1 \right) ,\\
\end{aligned}
\end{equation}
where $\mu_j$ is a binary mask with the same shape as $W_j$ and $\mathbb{I}(\cdot)$ is the elementwise indicator function.

As a fundamental module of 1-bit multilayer perceptrons (MLPs), a binary linear layer can be expressed as
\begin{equation}
\label{eq:blinear}
\begin{aligned}
	A_{j+1}=\phi \left( \Lambda _{j}^{\mathrm{b}}(A_j;W_j) \right)
	=\phi \left( \kappa _j\odot \left( A_{j}^{\mathrm{b}}\circledast _{\mathrm{lin}}W_{j}^{\mathrm{b}} \right) +b_j \right) ,\\
\end{aligned}
\end{equation}
where $\Lambda_j^{\mathrm b}(\cdot;\cdot)$ denotes the binary linear operation, and $\kappa_j$ and $b_j$ are the output scaling factor and the learnable output bias, respectively.
Similarly, a binary convolution layer can be expressed as
\begin{equation}
\label{eq:bconv}
\begin{aligned}
	A_{j+1}=\phi \left( \mathcal{C} _{j}^{\mathrm{b}}(A_j;W_j) \right)
	=\phi \left( \kappa _j\odot \left( A_{j}^{\mathrm{b}}\circledast _{\mathrm{conv}}W_{j}^{\mathrm{b}} \right) +b_j \right) ,\\
\end{aligned}
\end{equation}
where $\mathcal{C}_j^{\mathrm b}(\cdot;\cdot)$ denotes the binary convolution operation. The operators $\circledast_{\mathrm{lin}}$ and $\circledast_{\mathrm{conv}}$ denote the binary general matrix multiplication and binary convolution, respectively. Both operations are implemented using XNOR and PopCount, as shown in Fig.~\ref{img: xnorpopcount}. In both layers, the sign function binarizes $A_j$, and $\phi(\cdot)$ is applied to the real-valued output of the binary operation. In PokeHRB (Section~\ref{sec: design}), the activation is RPReLU~\cite{reactnet}, which is applied after batch normalization and the addition of the local bypass, as in~\eqref{eq:pokehrb}.

\section{Method}

\begin{figure*}
\centering
\includegraphics[width=6.8in, keepaspectratio]{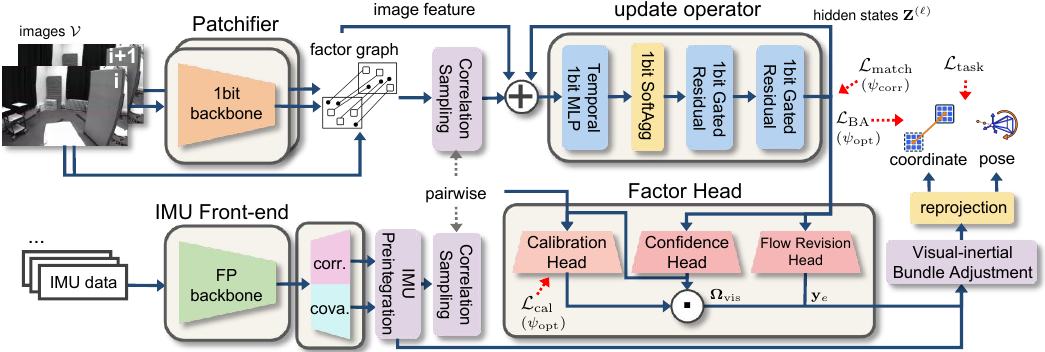}
\caption{%
Overview of the PokeVIO framework. The 1-bit visual front-end predicts a flow revision and confidence for each factor, while a real-valued IMU front-end produces preintegrated inertial constraints. The confidence calibration head uses the visual and inertial cues of each visual factor to calibrate the visual confidence, and the visual-inertial BA jointly optimizes camera poses and patch geometry. Red dotted arrows mark the task loss $\mathcal L_{\mathrm{task}}$ and the proxy losses $\mathcal L_{\mathrm{match}}$, $\mathcal L_{\mathrm{BA}}$, and $\mathcal L_{\mathrm{cal}}$ of the auxiliary terms $\psi_{\mathrm{corr}}$ and $\psi_{\mathrm{opt}}$ (Section~\ref{sec:auxiliary}). The images $\mathcal V$, hidden states $\mathbf Z^{(\ell)}$, match locations $\mathbf y_e$, and visual weight $\boldsymbol\Omega_{\mathrm{vis}}$ are the quantities of the IB formulation (Section~\ref{sec:formulation}). Gray boxes denote modules with learnable parameters. The corr. and cova. denote the corrections and covariances predicted for the IMU measurements.
}
\label{img: framework}
\end{figure*}

\subsection{Baseline Construction and Problem Formulation}
\label{sec:formulation}
\textbf{Real-Valued Differentiable VIO.}
Fig.~\ref{img: ratiobalance}(a) shows the real-valued base model of PokeVIO. It couples two learned front-ends with a visual-inertial BA, and every module between the sensor inputs and the estimated states is differentiable.
Following DPVO~\cite{teed2023deep} (Section~\ref{sec:dpvo}), the visual front-end predicts a flow revision and a confidence for every factor at each recurrent update, and the flow revision gives the predicted match location.
Following AirIMU~\cite{Qiu2023AirIMULU}, the inertial front-end corrects the raw IMU measurements between consecutive keyframes and predicts their uncertainty. A differentiable implementation of IMU preintegration~\cite{Forster2015IMUPreintegration} then converts the corrected measurements into relative-motion constraints and propagates the predicted uncertainty into their covariance.

We extend the differentiable BA of DPVO into a tightly coupled visual-inertial BA over the state $\mathbf{x}$ in~\eqref{eq:vi_state}, in which the predicted confidences and inertial covariances set the balance between the visual and inertial constraints.
A visual residual is $\mathbf{r}_e$ in~\eqref{eq:visual_cost}, with the projection $\mathbf{u}_e$ in~\eqref{eq:patch_projection} computed from the estimated state $\mathbf{x}$ through the fixed camera-IMU extrinsics. An inertial residual $\mathbf{r}_{ij}$ is the mismatch between the IMU states of consecutive keyframes $i$ and $j$ and their preintegrated relative motion. The BA estimates $\mathbf{x}$ by minimizing the cost function:
\begin{equation}
\begin{aligned}
Q(\mathbf{x})&={}\frac{1}{2}\sum_{e\in\mathcal{E}}\mathbf{r}_e(\mathbf{x})^{\top}\operatorname{diag}(\mathbf{w}_e)\,\mathbf{r}_e(\mathbf{x})\\
&+\frac{1}{2}\sum_{(i,j)\in\mathcal{P}}\mathbf{r}_{ij}(\mathbf{x})^{\top}\boldsymbol{\Omega}_{ij}\,\mathbf{r}_{ij}(\mathbf{x}),
\end{aligned}
\label{vi_obj}
\end{equation}
where the first term is $Q_{\mathrm{vis}}$ in~\eqref{eq:visual_cost}, $\mathcal{P}$ is the set of these keyframe pairs, and $\boldsymbol{\Omega}_{ij}$ is the inverse preintegration covariance~\cite{Forster2015IMUPreintegration}. We write $\mathbf{r}_{\mathrm{vis}}$ and $\mathbf{r}_{\mathrm{imu}}$ for the stacked visual and inertial residuals and $\boldsymbol{\Omega}_{\mathrm{vis}}$ and $\boldsymbol{\Omega}_{\mathrm{imu}}$ for their block-diagonal weights. The minimizer of~\eqref{eq:visual_cost} considers only the confidence of the visual term, whereas the minimizer in~\eqref{vi_obj} depends on the weight of the visual term relative to the inertial one. We minimize $Q$ with Gauss-Newton (GN) optimization after each recurrent update, and the updated states give the patch projections for the next update. At inference, each incoming frame triggers one recurrent update followed by one BA update, and the number of GN iterations per BA update is capped at six unless stated otherwise. Each GN iteration is a differentiable function of the predicted match locations, confidences, and inertial covariances, so gradients can propagate from the estimated states back to both front-ends.

\textbf{Problem Formulation.}
To study the effect of binarization, we construct a naive 1-bit VIO baseline by applying ReActNet~\cite{reactnet} binarization only to the visual front-end, while keeping the inertial front-end and the visual-inertial BA unchanged.
We view this baseline as a recurrent process in which each iteration $\ell$ consists of a recurrent update followed by a visual-inertial BA update. In this process, we formulate the two problems of Section~\ref{sec: intro}, namely what information the 1-bit representation retains and how its confidences weight the visual constraints.
Let $\mathcal{V}$ denote the input images, $\mathbf{Y}$ the ground-truth counterparts of the predicted match locations $\mathbf{y}_e$, and $\mathbf{Z}^{(\ell)}$ the hidden states of the factors after the $\ell$-th recurrent update, from which the flow revisions are predicted (Section~\ref{sec:dpvo}). Fig.~\ref{img: framework} marks these quantities in the pipeline. Under the IB principle~\cite{tishby2015deep}, $\mathbf{Z}^{(\ell)}$ should retain the information about $\mathbf{Y}$ and discard the rest of $\mathcal{V}$. Omitting the iteration index, we write this trade-off conceptually as
\begin{equation}
\mathrm{IB}\left( \mathcal{V} ,\mathbf{Y},\mathbf{Z} \right) =\min_{\boldsymbol{\theta }_{\mathrm{vis}}} \,\,I\left( \mathcal{V} ,\mathbf{Z} \right) -\sigma I\left( \mathbf{Z},\mathbf{Y} \right) ,
\label{eq:representation_ib}
\end{equation}
where $\boldsymbol{\theta}_{\mathrm{vis}}$ denotes the parameters of the 1-bit visual front-end, $I(\cdot,\cdot)$ denotes mutual information, and $\sigma$ balances compression and retention. This equation describes what training with $\mathcal{L}_{\mathrm{task}}$ asks of the representation, and Section~\ref{sec:auxiliary} extends it into our training objective. Aggressive binarization can discard correspondence-relevant information along with input redundancy, which makes the match locations predicted across recurrent updates less accurate and less stable (Fig.~\ref{img: tartanairkp}).

Beyond the match locations in~\eqref{eq:representation_ib}, the BA also uses the predicted confidences. During each BA update, the predicted match locations, their confidences, and the preintegrated inertial measurements are held fixed, so $\boldsymbol{\Omega}_{\mathrm{vis}}$ and $\boldsymbol{\Omega}_{\mathrm{imu}}$ in~\eqref{vi_obj} are constant. Since binarization leaves $\boldsymbol{\Omega}_{\mathrm{imu}}$ unchanged, it shifts the balance between the two terms only through the magnitude of the visual confidences, which~\eqref{eq:representation_ib} does not constrain.

Therefore, as discussed in Section~\ref{sec: intro}, binarizing the visual front-end introduces two problems: representation degradation and weakened visual constraints, i.e., an imbalance between the visual and inertial terms of~\eqref{vi_obj}.

\subsection{PokeVIO Module Design}
\label{sec: design}

\textbf{Overall Architecture.} Fig.~\ref{img: framework} shows PokeVIO. It keeps the pipeline of the real-valued VIO in Section~\ref{sec:formulation}, including the IMU front-end and the visual-inertial BA, and differs in two respects. The visual front-end is 1-bit, i.e., the encoders of the Patchifier, which builds the factor graph (Section~\ref{sec:dpvo}), and the update operator are binarized. A confidence calibration head predicts one gain per BA window that adjusts the visual confidences before BA. We describe the encoder block and the calibration head below, and the training objectives in Section~\ref{sec:auxiliary}.

\begin{figure}[t]
\centering
\includegraphics[width=3.5in, keepaspectratio]{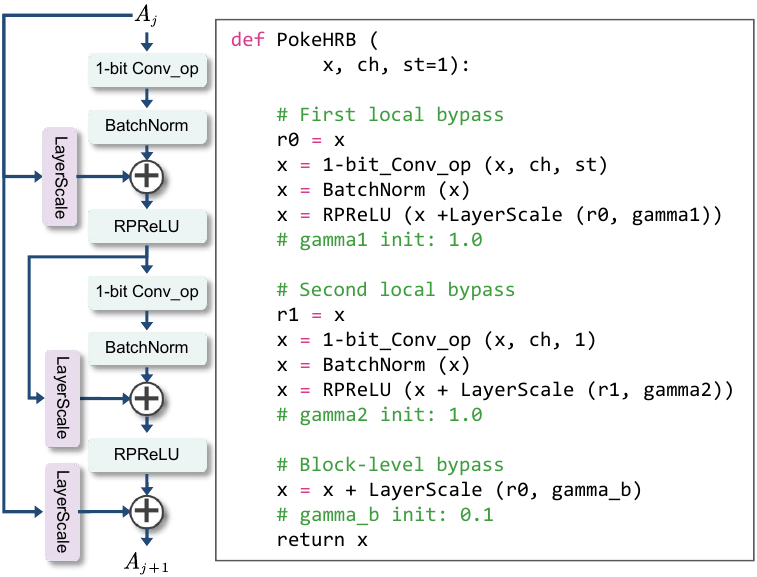}
\caption{Overview of Pocket Hierarchical Residual Block (PokeHRB). “r0” is the block input, which feeds the first local bypass and the block-level bypass; “r1” is the first RPReLU output, which feeds the second local bypass; “ch” is the number of output channels; and “st” is the stride.
}
\label{img: pokehrb}
\end{figure}

\textbf{PokeHRB.} To reduce representation degradation, we propose PokeHRB to replace the residual blocks of DPVO~\cite{teed2023deep} in the matching-feature and context encoders, i.e., the 1-bit backbone of the visual front-end in Fig.~\ref{img: framework}. Unlike in single-pass vision tasks, their features are reused. The encoders run once per keyframe, and every later recurrent update queries their features to revise pose, inverse depth, and flow, so information lost during encoding cannot be recovered by the updates. A binary convolution keeps only the sign of each input element and discards its magnitude. Bi-Real Net~\cite{birealnet} and ReActNet~\cite{reactnet} therefore keep a local real-valued bypass around each binary convolution, i.e., a shortcut that adds the real-valued input of the convolution to its output. PokeHRB keeps this bypass and, inspired by~\cite{zhang2022pokebnn, Zhang2024BinarizedLR}, adds two components. First, learnable channel-wise scales (LayerScale in Fig.~\ref{img: pokehrb}) weight the bypasses, so that each channel sets how much real-valued information it adds to the binary output. Second, a scaled block-level bypass adds the block input to the block output. Because each local bypass is added before an activation, the block input would otherwise reach the output only through two nonlinearities; the block-level bypass gives it a direct real-valued path. Each component could reduce the trajectory error (Table~\ref{tab:ablation-pokehrb}).

The $j$-th PokeHRB (Fig.~\ref{img: pokehrb}) maps its input $A_j$ to $A_{j+1}$ as
\begin{equation}
\label{eq:pokehrb}
\begin{aligned}
A_{j,1}&=\phi\left(\mathrm{BN}\left(\mathcal{C}_{j,1}^{\mathrm b}(A_j;W_{j,1})\right)+\boldsymbol{\gamma}_1\odot A_j\right),\\
A_{j,2}&=\phi\left(\mathrm{BN}\left(\mathcal{C}_{j,2}^{\mathrm b}(A_{j,1};W_{j,2})\right)+\boldsymbol{\gamma}_2\odot A_{j,1}\right),\\
A_{j+1}&=A_{j,2}+\boldsymbol{\gamma}_b\odot A_j,
\end{aligned}
\end{equation}
where $A_{j,1}$ and $A_{j,2}$ are the outputs of the first and second activation of the block ($A_j$ and $A_{j,1}$ are r0 and r1 in Fig.~\ref{img: pokehrb}), $\mathcal{C}_{j,1}^{\mathrm b}(\cdot;\cdot)$ and $\mathcal{C}_{j,2}^{\mathrm b}(\cdot;\cdot)$ are its two binary convolution operations in~\eqref{eq:bconv} with real-valued weights $W_{j,1}$ and $W_{j,2}$, $\phi(\cdot)$ is the nonlinear activation, which is RPReLU~\cite{reactnet} here, $\mathrm{BN}(\cdot)$ denotes batch normalization, $\boldsymbol{\gamma}_1$ and $\boldsymbol{\gamma}_2$ are the local scales, and $\boldsymbol{\gamma}_b$ is the block-level scale. In the bypass terms, $A_j$ is projected when dimension matching is required. Each scale is a vector with one entry per output channel, broadcast across spatial dimensions, so a block adds only three real-valued parameters per output channel. Apart from any projection required for dimension matching, the bypasses and their scaling require only elementwise addition and multiplication, with no additional convolution layers. The scales do not depend on the input. Gates computed from input statistics, such as the mean, mean absolute value, and standard deviation~\cite{Zhang2024BinarizedLR, Zhu2026BinarizedHR}, would add far more inference latency than the binary convolutions save (Section~\ref{sec:ablation}).

\begin{figure}[t]
\centering
\includegraphics[width=3.5in, keepaspectratio]{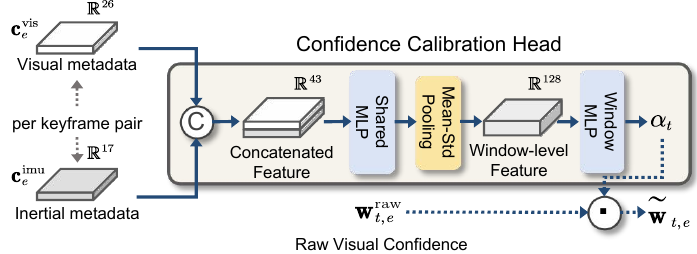}
\caption{Confidence calibration head. A shared MLP embeds the concatenated visual metadata $\mathbf c_e^{\mathrm{vis}}$ and inertial metadata $\mathbf c_e^{\mathrm{imu}}$ of each visual factor $e$. A second MLP maps the mean and standard deviation of the embeddings over all factors to the gain $\alpha_t$, which multiplies the confidence $\mathbf w_{t,e}^{\mathrm{raw}}$ of every factor.}
\label{img: head}
\end{figure}

\leavevmode\phantomsection\label{sec:calib-head}\textbf{Confidence Calibration Head}.
Weighting different sources of information is a long-standing problem in sensor fusion~\cite{fei2026mac, boche2022visual, mehra1970identification}. In the visual-inertial BA, the weight of the visual constraints relative to the inertial constraints depends on the confidence predicted by the 1-bit visual front-end, which may remain poorly adjusted even with improved match locations: with the same 1-bit visual front-end but without confidence calibration, the system frequently fails on EuRoC MH\_02 (Section~\ref{sec:ablation}). Therefore, we propose a lightweight head that predicts a single calibration gain $\alpha_t$ shared by all visual factors in BA window $t$, as illustrated in Fig.~\ref{img: head}. For brevity, we omit the recurrent iteration index $\ell$ below.

For each visual factor $e\in\mathcal E$ (Section~\ref{sec:dpvo}), the head takes the concatenation $\mathbf c_e$ of visual metadata $\mathbf c_e^{\mathrm{vis}}\in\mathbb R^{26}$ and inertial metadata $\mathbf c_e^{\mathrm{imu}}\in\mathbb R^{17}$. The visual metadata contains the two logits of the confidence $\mathbf w_e$, the flow revision, the visual residual before BA, the normalized image coordinates of the patch center, the signed and absolute index gaps between the source and target keyframes, and eight statistics of the $7\times7$ correlation at each of the two feature resolutions, namely the 2D soft-argmax offset, its 2D difference from the flow revision, the peak probability, the entropy, the margin between the two highest scores, and the spatial spread. The inertial metadata are computed over the consecutive keyframe pairs between the source and target keyframes. They contain a 2D rotation cue, i.e., the offset of $\mathbf y_e$ from the projection of the patch center into the target keyframe under the bias-corrected preintegrated rotation alone, with a validity flag; the duration, rotation angle, and velocity-change norm, each summed over the pairs; and, averaged over the pairs, the mean magnitude and vector standard deviation of the angular velocity and of the specific force, the logarithms of the mean diagonal preintegration variances of position, rotation, and velocity, and the root mean square, maximum absolute value, and fraction above a threshold of the covariance-whitened inertial residuals at the current estimate, together with the number of pairs.

We denote $\mathrm{MLP}_1$, which maps each $\mathbf c_e$ to an embedding, and the embeddings are pooled over all factors:
\begin{equation}
\mathbf z_t=\Big[\operatorname*{mean}_{e\in\mathcal E}\mathrm{MLP}_1(\mathbf c_e),\ \operatorname*{std}_{e\in\mathcal E}\mathrm{MLP}_1(\mathbf c_e)\Big],
\label{eq:calib_set_pool}
\end{equation}
where $\mathbf z_t$ is the window-level feature, and $\operatorname{mean}$ and $\operatorname{std}$ are taken elementwise. This pooling is order-invariant and accepts any number of factors. A second MLP, $\mathrm{MLP}_2$, maps $\mathbf z_t$ to a scalar that gives the gain and the adjusted confidences as
\begin{equation}
\begin{aligned}
\alpha_t=\exp\!\left[\ln(\alpha_{\max})\tanh\!\big(\mathrm{MLP}_2(\mathbf z_t)\big)\right], \ \ \
\widetilde{\mathbf w}_{t,e}=\alpha_t\mathbf w_{t,e}^{\mathrm{raw}},
\end{aligned}
\label{eq:calib_shared_gain}
\end{equation}
where $\alpha_{\max}$ is the upper bound of the gain, $\mathbf w_{t,e}^{\mathrm{raw}}$ is the raw confidence $\mathbf w_e$ (Section~\ref{sec:dpvo}) predicted by the 1-bit front-end for factor $e$ in window $t$, and $\widetilde{\mathbf w}_{t,e}$ is the adjusted confidence. The shared gain preserves the relative confidences of the factors and leaves the predicted match locations unchanged. We analyze its effect on the visual-inertial BA in Section~\ref{sec: analysis}.

\subsection{Two-Stage Training}
\label{sec:auxiliary}

\textbf{Auxiliary Objective}.
To reduce information loss from the 1-bit constraint, we introduce teacher-guided auxiliary supervision for training PokeVIO.
We use a pretrained real-valued DPVO~\cite{teed2023deep} as an offline teacher in both training stages.
The first stage guides the recurrent 1-bit visual front-end (the student), while the second stage uses the teacher confidence to train the confidence calibration head.
Based on this, following~\eqref{eq:representation_ib}, the training objective is extended to:
\begin{equation}
\begin{aligned}
\mathrm{IB}_{\mathrm{aux}}(\mathcal{V} ,\mathbf{Y},\mathbf{Z})=\min_{\boldsymbol{\theta }_{\mathrm{vis}}} \,\,I(\mathcal{V} ,\mathbf{Z})-\sigma I(\mathbf{Z},\mathbf{Y})-\sigma _{\mathrm{aux}}\psi ,
\end{aligned}
\label{eq:aux_ib}
\end{equation}
where $\psi$ is the auxiliary objective in~\eqref{eq:aux_information} with weight $\sigma_{\mathrm{aux}}$.

The student and teacher process the same window, patches, and visual factors, so we can compare their outputs factor by factor. These outputs are the predicted match locations $\mathbf y_e$, the BA displacements $\mathbf F_e$ of the patch projections in~\eqref{eq:proj}, and the visual weight $\boldsymbol\Omega_{\mathrm{vis}}$ in~\eqref{vi_obj} (Fig.~\ref{img: framework}). The auxiliary objective is
\begin{equation}
\psi=\underbrace{I\big(\{\mathbf y_e\},\{\mathbf y_e^{\prime}\}\big)}_{\psi_{\mathrm{corr}}}+\underbrace{I\big((\{\mathbf F_e\},\boldsymbol\Omega_{\mathrm{vis}}),(\{\mathbf F_e^{\prime}\},\boldsymbol\Omega_{\mathrm{vis}}^{\prime})\big)}_{\psi_{\mathrm{opt}}},
\label{eq:aux_information}
\end{equation}
where $\{\cdot\}$ collects a quantity over all factors $e\in\mathcal E$, the prime marks the real-valued teacher counterpart of a quantity here and below, $\psi_{\mathrm{corr}}$ encourages the student to preserve teacher information relevant to correspondence prediction, and $\psi_{\mathrm{opt}}$ captures information about the subsequent BA update. Together, the two terms motivate supervision of the predicted match locations, the BA displacements of the patch projections, and the visual weight.

\textbf{Proxy Losses.} The mutual information in~\eqref{eq:aux_ib} and~\eqref{eq:aux_information} involves high-dimensional continuous variables, has no closed form, and is costly and noisy to estimate during training. We therefore optimize tractable proxies instead, with $\mathcal{L}_{\mathrm{task}}$ for the IB terms of~\eqref{eq:representation_ib} and teacher-distillation losses for $\psi_{\mathrm{corr}}$ and $\psi_{\mathrm{opt}}$. Intuitively, the more accurately the teacher output can be predicted from the student output, the more information the two share. Formally, since the teacher is frozen, each term of~\eqref{eq:aux_information} is bounded from below, up to a constant, by the log-likelihood of the teacher output under a prediction made from the student output~\cite{ahn2019variational}. Just as a Gaussian noise model turns the negative log-likelihood into the least-squares cost of BA, a Laplace model turns it into an $L_1$ distance, so the $L_1$-type terms of the distillation losses below maximize this lower bound.

For $\psi_{\mathrm{corr}}$, we adopt match-location distillation in the first training stage, which trains the student to recover the teacher's match locations on the same factors. We denote by $\mathbf y_e$ and $\mathbf y_e^\prime$ the student and teacher predicted match locations of factor $e$ (Section~\ref{sec:dpvo}), each obtained by adding the flow revision predicted by the respective model to its current projection. Omitting the iteration index $\ell$, we minimize
\begin{equation}
\mathcal{L} _{\mathrm{match}}=\frac{1}{|\mathcal{E} |}\sum_{e\in \mathcal{E} }{\left\| \mathbf{y}_{e}-\mathbf{y}_{e}^{\prime} \right\|_1},
\label{eq:aux_target}
\end{equation}
where $\|\cdot\|_1$ denotes the smooth $L_1$ loss. As absolute image locations, $\mathbf y_e$ and $\mathbf y_e^\prime$ provide a shared reference for the two models even when their geometric states differ.

For $\psi_{\mathrm{opt}}$, we supervise the BA displacements $\mathbf F_e$ through BA-displacement distillation in the first stage and the visual weight through teacher-guided training of the confidence calibration head in the second stage.
In the first stage, for each factor, we define the BA displacement as the change in the patch projection after BA:
\begin{equation}
\begin{aligned}
\mathbf F_e &= \widehat{\mathbf u}_e^{+}-\widehat{\mathbf u}_e,
\qquad
\mathbf F_e^\prime = \widehat{\mathbf u}_e^{\prime+}-\widehat{\mathbf u}_e^\prime,
\end{aligned}
\label{eq:proj}
\end{equation}
where, for factor $e$, $\mathbf F_e,\mathbf F_e^\prime\in\mathbb{R}^{2}$ denote the student and teacher BA displacements, $\widehat{\mathbf u}_e$ and $\widehat{\mathbf u}_e^{+}$ are the student patch-center projections before and after the BA update, and $\widehat{\mathbf u}_e^{\prime}$ and $\widehat{\mathbf u}_e^{\prime+}$ are the corresponding teacher projections.  Each model performs BA using its own predicted match locations and confidences.
With $s_F^\prime$ denoting the root-mean-square magnitude of the teacher BA displacements, we minimize
\begin{equation}
\mathcal{L} _{\mathrm{BA}}=\left\|\frac{\mathbf{F}-\mathbf{F}^{\prime}}{s_{F}^{\prime}}\right\|_1+\left[ 1-\cos _{\mathbf{w}^{\prime}}\left( \mathbf{F},\mathbf{F}^{\prime} \right) \right],
\label{eq:aux_field}
\end{equation}
where $\mathbf F$ and $\mathbf F^\prime$ stack $\mathbf F_e$ and $\mathbf F_e^\prime$ over all factors $e\in\mathcal E$, $\|\cdot\|_1$ is the smooth $L_1$ loss in~\eqref{eq:aux_target}, here averaged over the factors, and $\cos_{\mathbf w^\prime}(\cdot,\cdot)$ is the cosine similarity with each coordinate weighted by the corresponding entry of $\mathbf w^\prime$, the stacked teacher confidences $\mathbf w_e^\prime$. When the teacher BA displacement is close to zero, we use only the smooth $L_1$ term.

In the second stage, we address the visual-weight part of $\psi_{\mathrm{opt}}$ by training the confidence calibration head to assign an appropriate visual weight in the visual-inertial BA. Only the weight of the visual constraints relative to the inertial constraints matters, and binarization does not change the inertial weights, so this relative weight changes only through the visual confidences. Our real-valued VIO uses the confidences of the real-valued front-end directly, and its visual constraints are not weakened (Fig.~\ref{img: ratiobalance}(c)). We therefore take the teacher confidences as the reference and use confidence distillation from the real-valued teacher as a proxy objective:
\begin{equation}
\mathcal{L} _{\mathrm{cal}}=\frac{1}{|\mathcal{S} |}\sum_{(t,e)\in \mathcal{S}}{\left| \ln \frac{\alpha _tw_{t,e}^{\mathrm{raw}}}{w_{t,e}^{\prime}} \right|}+\frac{1}{B}\sum_{t=1}^B{\left| \hat{g}_t-g_{t}^{*} \right|,}
\label{eq:aux_calibration}
\end{equation}
where $\alpha_t$ is the calibration gain in~\eqref{eq:calib_shared_gain}, $w_{t,e}^{\mathrm{raw}}$ and $w_{t,e}^{\prime}$ denote a single component (the coordinate index is omitted) of the student confidence $\mathbf w_{t,e}^{\mathrm{raw}}$ and of the corresponding teacher confidence, $\mathcal S$ is the set of sampled valid components over all windows, factors, and coordinates in a batch, $|\mathcal S|$ is its size, and $B$ is the number of windows in a batch. The predicted log-gain is $\hat g_t=\ln\alpha_t$, and its target $g_t^*$ is the average of $\ln w_{t,e}^{\prime}-\ln w_{t,e}^{\mathrm{raw}}$ over the valid confidence components of window $t$. The first term aligns the adjusted confidences with the teacher, while the second supervises their shared gain.

Accordingly, the complete training objective is:
\begin{equation}
\mathcal L_{\mathrm{total}}={\underbrace{\mathcal L_{\mathrm{task}}}_{\mathrm{main\ task}}}+{\underbrace{\lambda_{\mathrm{match}}\mathcal L_{\mathrm{match}}}_{\mathrm{proxy\ for\ }\psi_{\mathrm{corr}}}}+{\underbrace{\lambda_{\mathrm{BA}}\mathcal L_{\mathrm{BA}}+\mathcal L_{\mathrm{cal}}}_{\mathrm{proxies\ for\ }\psi_{\mathrm{opt}}}},
\label{eq:aux_total}
\end{equation}
where $\mathcal{L}_{\mathrm{task}}$ consists of the patch-based optical flow and pose losses of DPVO~\cite{teed2023deep}, and $\lambda_{\mathrm{match}}$ and $\lambda_{\mathrm{BA}}$ are adaptive loss weights set by a gradient-norm budget (Section~\ref{sec:impl}). The first stage trains the 1-bit visual front-end with $\mathcal L_{\mathrm{task}}$, $\mathcal L_{\mathrm{match}}$, and $\mathcal L_{\mathrm{BA}}$. The second stage freezes both front-ends and trains only the confidence calibration head with $\mathcal L_{\mathrm{cal}}$.

\subsection{Theoretical Analysis}
\label{sec: analysis}
\textbf{Analysis of Confidence Calibration.}
A monocular camera cannot observe the metric scale, because multiplying all camera positions and scene depths by the same constant leaves every reprojection unchanged. Since the keyframes older than a BA window stay fixed (Section~\ref{sec:notation}), the scale of the window can be held only by the inertial factors, whose preintegrated IMU measurements are metric, and by the visual factors that involve these fixed keyframes. To quantify the comparison in Fig.~\ref{img: ratiobalance}(c) and how confidence calibration changes it, we apply a small scale change to the window and measure how much the weighted visual and inertial residuals change. Since the BA minimizes these weighted residuals, the type of constraint whose weighted residuals change more resists the scale change more strongly.

We scale the window by $s>0$ about the newest fixed keyframe. For each keyframe in the window, the scaling multiplies by $s$ its velocity and the offset of its camera center from that of this fixed keyframe, and it multiplies the depth of each patch in the window by $s$, i.e., divides its inverse depth by $s$. The orientations, the biases, and the fixed keyframes stay unchanged, and $s=1$ gives the current estimate. With fixed orientations and camera-IMU extrinsics, each IMU position in the state shifts by the same vector as its camera center. For a visual factor whose source and target keyframes are both in the window, the scaling leaves the reprojection $\mathbf u_e$ in~\eqref{eq:patch_projection} unchanged, because the offset between the two camera centers and the patch depth are both multiplied by $s$ while the orientations stay fixed.

Evaluated at the scaled state, the residuals $\mathbf r_{\mathrm{vis}}$ and $\mathbf r_{\mathrm{imu}}$ become functions of $s$, and to first order a small scale change changes them by $s-1$ times their derivatives at $s=1$. The visual and inertial scale-constraint strengths are the squared norms of these derivatives weighted by $\boldsymbol\Omega_{\mathrm{vis}}$ and $\boldsymbol\Omega_{\mathrm{imu}}$ in~\eqref{vi_obj}, and their log ratio is
\begin{equation}
r_{\mathrm{sc}}=\log_{10}\left.\frac{(\mathrm d\mathbf r_{\mathrm{vis}}/\mathrm ds)^{\top}\boldsymbol\Omega_{\mathrm{vis}}\,(\mathrm d\mathbf r_{\mathrm{vis}}/\mathrm ds)}{(\mathrm d\mathbf r_{\mathrm{imu}}/\mathrm ds)^{\top}\boldsymbol\Omega_{\mathrm{imu}}\,(\mathrm d\mathbf r_{\mathrm{imu}}/\mathrm ds)}\right|_{s=1}.
\label{eq:strength}
\end{equation}
When both strengths are positive, $r_{\mathrm{sc}}>0$ means that the visual constraints react more strongly to the scale change, and \mbox{$r_{\mathrm{sc}}<0$} means that the inertial constraints do.

Since the visual weight $\boldsymbol\Omega_{\mathrm{vis}}$ in~\eqref{vi_obj} is linear in the confidence, calibration multiplies the $\boldsymbol\Omega_{\mathrm{vis}}$ obtained from the raw confidences by the gain $\alpha_t$ in~\eqref{eq:calib_shared_gain}. At the same state estimate, calibration leaves the residuals, their derivatives, and $\boldsymbol\Omega_{\mathrm{imu}}$ unchanged, because it changes only the visual confidences, not the predicted match locations. It therefore multiplies the visual scale-constraint strength by $\alpha_t$, leaves the inertial one unchanged, and adds $\log_{10}\alpha_t$ to $r_{\mathrm{sc}}$. A gain $\alpha_t>1$ thus makes the visual constraints react more strongly to the scale change relative to the inertial ones, and $\alpha_t<1$ less strongly.

\textbf{Analysis of Gradient Backpropagation.}
We analyze when match-location distillation in~\eqref{eq:aux_target} and BA-displacement distillation in~\eqref{eq:aux_field} reduce the error of the STE-based gradients that train the 1-bit visual front-end.

Let $\mathbf h_0$ and $\mathbf a$ denote the task gradient and the auxiliary gradient, i.e., the gradients with respect to $\boldsymbol\theta_{\mathrm{vis}}$ of $\mathcal L_{\mathrm{task}}$ and of $\lambda_{\mathrm{match}}\mathcal L_{\mathrm{match}}+\lambda_{\mathrm{BA}}\mathcal L_{\mathrm{BA}}$ in~\eqref{eq:aux_total}, respectively. Both are computed with the STE in~\eqref{eq:bi-act} and~\eqref{eq:bi-weight}, and training with the auxiliary losses uses $\mathbf h_0+\mathbf a$ instead of $\mathbf h_0$. The adaptive weights $\lambda_{\mathrm{match}}$ and $\lambda_{\mathrm{BA}}$ are treated as constants during backpropagation, and their variation between batches is part of the randomness of $\mathbf a$.

Because the sign function has zero gradient almost everywhere, we measure the error of the STE-based gradients against a reference gradient $\mathbf h^*$, the gradient with respect to $\boldsymbol\theta_{\mathrm{vis}}$ of the expected smoothed task loss. The smoothed task loss is the task loss of the same student with all sign functions replaced by $\tanh$ with its argument divided by a fixed temperature, a smooth approximation of the sign function. For this analysis of a single training step, we fix the current parameters and training history and take expectations over training samples and patch sampling, so $\mathbf h^*$ is fixed, whereas $\mathbf h_0$ and $\mathbf a$ are random.

We call the expected squared distance between an STE-based gradient and $\mathbf h^*$ its mean squared gradient error. If $\mathbf h_0$ and $\mathbf a$ have finite second moments, expanding the squares shows that adding $\mathbf a$ changes this error by
\begin{equation}
\begin{aligned}
&\mathbb E\|\mathbf h_0+\mathbf a-\mathbf h^*\|_2^2-\mathbb E\|\mathbf h_0-\mathbf h^*\|_2^2\\
&\quad=\|\mathbb E[\mathbf a]\|_2^2+\operatorname{tr}\operatorname{Cov}(\mathbf a)\\
&\qquad-2\langle\mathbf h^*-\mathbb E[\mathbf h_0],\mathbb E[\mathbf a]\rangle+2\operatorname{tr}\operatorname{Cov}(\mathbf h_0,\mathbf a),
\end{aligned}
\label{eq:poke_aux_theory_3}
\end{equation}
where $\operatorname{Cov}(\mathbf a)$ is the covariance of $\mathbf a$ and $\operatorname{Cov}(\mathbf h_0,\mathbf a)$ is the cross-covariance of $\mathbf h_0$ and $\mathbf a$, which is generally nonzero because both gradients come from the same network and samples. Its trace is the expected inner product of the noise of the two gradients, i.e., of their deviations from their means, so a positive trace means that the two noise terms add up instead of averaging out. By~\eqref{eq:poke_aux_theory_3}, adding $\mathbf a$ reduces the mean squared gradient error if and only if
\begin{equation}
\begin{aligned}
&\underbrace{2\bigl(\langle\mathbf h^*-\mathbb E[\mathbf h_0],\mathbb E[\mathbf a]\rangle-\operatorname{tr}\operatorname{Cov}(\mathbf h_0,\mathbf a)\bigr)}_{\text{benefit}}\\
&\quad>\underbrace{\|\mathbb E[\mathbf a]\|_2^2+\operatorname{tr}\operatorname{Cov}(\mathbf a)}_{\text{cost}}.
\end{aligned}
\label{eq:poke_aux_theory_cond}
\end{equation}

The difference $\mathbf h^*-\mathbb E[\mathbf h_0]$ in~\eqref{eq:poke_aux_theory_3}, which we call the STE bias, is a systematic error of the task gradient that more samples cannot average out, so the task loss alone cannot correct it. The auxiliary gradient can correct it only through its mean, which therefore needs a positive inner product with the STE bias. Since scaling $\mathbf a$ by a positive factor scales the benefit in~\eqref{eq:poke_aux_theory_cond} linearly but the cost quadratically, any auxiliary gradient with a positive benefit lowers the error once it is scaled down sufficiently, which motivates the gradient-norm budget in Section~\ref{sec:impl}.

A smaller gradient error also gives a larger guaranteed decrease of the expected smoothed task loss. If the gradient of this loss is Lipschitz continuous, one gradient-descent step whose step size is the inverse of the Lipschitz constant lowers the loss in expectation by at least half the step size times the difference between $\|\mathbf h^*\|_2^2$ and the mean squared gradient error of the gradient used. Whenever~\eqref{eq:poke_aux_theory_cond} holds, the auxiliary losses therefore raise this guaranteed decrease by half the step size times the error reduction.

\section{Experiments}
\label{sec: experiment}
\subsection{Datasets}

We evaluate PokeVIO on four visual-inertial datasets, EuRoC, TUM-VI, Oxford Spires, and UZH-FPV, and its VO version on TartanAir. On these four datasets, following prior work~\cite{Qiu2023AirIMULU}, we train the IMU network and the confidence calibration head on sequences not used for testing. We report the root mean square error (RMSE) of the absolute trajectory error (ATE)~\cite{sturm2012benchmark} after SE(3) alignment for VIO methods and Sim(3) alignment for VO methods, as the median of five runs.

\textbf{EuRoC}.
The EuRoC dataset~\cite{burri2016euroc} was recorded on a micro aerial vehicle flown manually in three environments. The sequences contain motion blur and highly irregular 6-DoF trajectories. Following common practice~\cite{wei2025botvio, Qiu2023AirIMULU}, we test on MH\_02, MH\_04, V1\_01, V1\_03, and V2\_02 sequences, and train our IMU front-end and calibration head on MH\_01, MH\_03, MH\_05, V1\_02, V2\_01, V2\_03 sequences.

\textbf{TUM-VI}.
The TUM-VI dataset~\cite{schubert2018tum} was recorded with a handheld rig that consists of a hardware-synchronized stereo fisheye camera and IMU. It covers rooms, corridors, a large hall (magistrale), and outdoor scenes, with fast motion, illumination changes, and low texture. Only the room sequences have motion-capture ground truth over the full trajectory. We test on room2, room4, room6, corridor2, corridor4, magistrale2, magistrale4, and magistrale6 sequences, and train our IMU front-end and calibration head on room1, room3, room5, corridor1, corridor3, corridor5, magistrale1, magistrale3, and magistrale5 sequences. The corridor and magistrale sequences leave the motion-capture room, so their ground truth is available only near the start and end.

\textbf{Oxford Spires}.
The Oxford Spires dataset~\cite{tao2026oxford} was collected on foot at six historic landmarks in Oxford with backpack-mounted equipment. The equipment carries three global-shutter color fisheye cameras, a LiDAR, and an IMU. The data include indoor and outdoor scenes and the transitions between them. They contain sudden illumination changes, narrow passages, and complex building structures. For the core sequences, the ground truth is obtained from the LiDAR scan. We test on Keble College 05, Observatory Quarter 01, Blenheim Palace 02, Christ Church 03, Christ Church 05, and Bodleian Library 02 sequences, and train our IMU front-end and calibration head on Keble College 02, Keble College 03, Keble College 04, Observatory Quarter 02, Blenheim Palace 01, Blenheim Palace 05, and Christ Church 02 sequences.

\textbf{UZH-FPV}.
The UZH-FPV dataset~\cite{delmerico2019we} was recorded on a racing drone flown aggressively by an expert pilot indoors and outdoors, with a forward-facing or a 45$^\circ$ downward-facing camera, and contains high speeds and large optical flow. We use the left-camera images ($640 \times 480$, about 30\,Hz) and the 500\,Hz IMU measurements from the Snapdragon sensor suite.
We test on Indoor forward 3, 6, and 7, Indoor 45$^\circ$ 2, 9, and 14, Outdoor forward 1, 3, and 5, and Outdoor 45$^\circ$ 1 sequences, and train our IMU front-end and calibration head on Indoor forward 5, 9, and 10 and Indoor 45$^\circ$ 4, 12, and 13 sequences.

\textbf{TartanAir}.
TartanAir~\cite{wang2020tartanair} is a large-scale synthetic dataset generated in photorealistic simulated environments built on AirSim. It covers diverse indoor and outdoor scenes and camera motions, with illumination changes, low light, bad weather, and dynamic objects. It provides accurate camera poses and other ground truth, such as depth and optical flow. We pretrain the 1-bit visual front-end on the monocular sequences of the original TartanAir dataset. We evaluate the VO version of PokeVIO on all 16 sequences of the monocular test split from the ECCV 2020 SLAM competition.

\subsection{Implementation Details}
\label{sec:impl}

PokeVIO is implemented in Python and PyTorch, with specific components like Patch correlation, Lie group operations, and the visual-inertial BA run as C++/CUDA extensions. 

Following prior works~\cite{teed2023deep, pan2024adaptive}, we train the 1-bit visual front-end on the left images of TartanAir.  Each training sample contains 15 frames at 640$\times$480, and we sample 80 patches per frame. The student is trained from random initialization for 240k steps with Adam, a batch size of 1, and a learning rate of 8e-5 that decays linearly to zero. Following DPVO~\cite{teed2023deep}, we fix the camera poses to the ground truth for the first 1k steps and update only the patch depths. After that, we gradually add $\mathcal{L}_{\mathrm{match}}$ in~\eqref{eq:aux_target} and $\mathcal{L}_{\mathrm{BA}}$ in~\eqref{eq:aux_field}. We set their weights $\lambda_{\mathrm{match}}$ and $\lambda_{\mathrm{BA}}$ adaptively from the exponential moving averages of the gradient norms of $\mathcal{L}_{\mathrm{task}}$ and each auxiliary loss.
For the IMU network, we train AirIMU~\cite{Qiu2023AirIMULU} separately for each dataset. With the visual front-end and IMU front-end frozen, we then train the confidence calibration head with $\mathcal{L}_{\mathrm{cal}}$ in~\eqref{eq:aux_calibration}. Both MLPs of the head have 64 hidden units. It is trained for 1k steps with AdamW, a learning rate of 1e-3, and a batch size of 8. We train the model on a single RTX PRO 6000 GPU.

\subsection{Evaluation of Overall Performance}
\textbf{Results on EuRoC Dataset}.
\begin{table}[t]
  \centering
  \caption{RMSE of the ATE (m) on the EuRoC test sequences. VO methods use Sim(3) alignment, and PokeVIO uses SE(3) alignment. M and I denote a monocular camera and an IMU. X denotes failure, and --- marks averages that include a failed sequence.}
  \label{tab:euroc-test}
  \footnotesize
  \setlength{\tabcolsep}{3.5pt}
  \begin{tabular}{@{}lc|cccccc@{}}
    \toprule
    Method & Sensor & MH02 & MH04 & V101 & V103 & V202 & Avg. \\
    \midrule
    SVO~\cite{forster2014svo}           & M   & 0.12 & 0.43 & 0.07 & X     & 0.11 & --- \\
    DSO~\cite{Engel2017DirectSO}        & M   & 0.05 & 3.81 & 0.09 & 0.90 & 0.13 & 1.00 \\
    OKVIS~\cite{leutenegger2013keyframe}& M+I & 0.37  & 0.27  & 0.09 & 0.21  & 0.17  & 0.22 \\
    VINS-Mono~\cite{qin2018vins}        & M+I & 0.15  & 0.32  & 0.08 & 0.18  & 0.10  & 0.17 \\
    OpenVINS~\cite{Geneva2020OpenVINSAR}& M+I & 0.24  & 0.31  & 0.08  & 0.06  & 0.07  & 0.15 \\
    VI-DSO~\cite{von2018direct}         & M+I & 0.04 & 0.13 & 0.06 & 0.10 & 0.06 & 0.08 \\
    DM-VIO~\cite{Stumberg2022DMVIODelayed}& M+I & 0.04 & 0.10 & 0.05 & 0.07 & 0.05 & 0.06 \\
    \midrule
    TartanVO~\cite{Wang2020TartanVOAG}  & M   & 0.33 & 1.15 & 0.45 & 0.62 & 0.75 & 0.66 \\
    DROID-VO~\cite{teed2021droid}       & M   & 0.12 & 0.40 & 0.10 & 0.16 & 0.12 & 0.18 \\
    DPVO~\cite{teed2023deep}            & M   & 0.06 & 0.14 & 0.05 & 0.09 & 0.05 & 0.08 \\
    DBA-Fusion~\cite{Zhou2024DBAFusionTI}&M+I & 0.80 & 0.46 & 0.11 & 0.11 & 0.15 & 0.33 \\
    SelfVIO~\cite{almalioglu2022selfvio}& M+I & 0.15  & 0.16  & 0.08  & 0.10  & 0.08  & 0.11 \\
    Ours (real-valued)                  & M+I & 0.08 & 0.14 & 0.04 & 0.06 & 0.05 & 0.07 \\
    Ours (naive 1-bit)                  & M+I & X    & 0.29 & 0.07 & 0.13 & 0.12 & ---   \\
    Ours (1-bit, noisy)                  & M+I & 0.07 & 0.49 & 0.10 & 0.09 & 0.09 & 0.17 \\
    Ours (1-bit)                        & M+I & 0.24 & 0.19 & 0.06 & 0.09 & 0.09 & 0.13 \\
    \bottomrule
  \end{tabular}
\end{table}
Table~\ref{tab:euroc-test} compares PokeVIO with traditional and learning-based VO and VIO methods and with its real-valued and naive 1-bit versions; the latter applies ReActNet~\cite{reactnet} binarization to the visual front-end (Section~\ref{sec:formulation}). Ours (1-bit, noisy) denotes PokeVIO trained with noisy labels instead of the ground truth, which is discussed later in this subsection. Among the traditional VO methods, DSO has an average error of 1.00\,m, and SVO fails on one sequence. The naive 1-bit version also fails on MH\_02. This agrees with Fig.~\ref{img: ratiobalance}(c), where the naive 1-bit version has a negative median of the log ratio $r_{\mathrm{sc}}$ in~\eqref{eq:strength} on MH\_02, meaning that its inertial constraints react more strongly to scale changes than its visual ones. In contrast, PokeVIO maintains stable tracking across all sequences. Although PokeVIO does not surpass state-of-the-art direct VIO methods such as DM-VIO, its average error is already lower than those of the widely used feature-based methods OKVIS, VINS-Mono, and OpenVINS. Among the learning-based methods, the real-valued version of PokeVIO has the lowest average error, comparable to that of DPVO, which uses $\mathrm{Sim}(3)$ rather than $\mathrm{SE}(3)$ alignment. It reduces the average error by 36\% and 79\% compared with SelfVIO and DBA-Fusion, respectively, which also use IMU measurements. PokeVIO's average error is 28\%, 61\%, and 80\% lower than those of the real-valued DROID-VO, DBA-Fusion, and TartanVO, respectively. On the four sequences other than MH\_02, PokeVIO also reduces the average error of the naive 1-bit version by 30\%.

\textbf{Results on TUM-VI Dataset}.
In Table~\ref{tab:tumvi-test}, DPVO has an average error of 3.35\,m even with $\mathrm{Sim}(3)$ alignment to correct the global scale. PokeVIO uses IMU measurements to constrain drift and reduces this error by 52\%. PokeVIO also completes all eight sequences, whereas the stereo method ROVIO fails on one sequence. The naive 1-bit version has an average error of 2.87\,m, 53\% higher than that of the real-valued version. PokeVIO reduces the average error by 44\% compared with the naive 1-bit version, and its average error is 14\% lower than that of the real-valued version. Although PokeVIO remains less accurate on average than traditional VIO methods such as DM-VIO, its average error is close to that of VINS-Mono. These results show that PokeVIO maintains competitive localization accuracy over long trajectories despite its 1-bit visual front-end.
\begin{table*}[t]
  \centering
  \caption{RMSE of the ATE (m) on the TUM-VI test sequences. VIO methods use SE(3) alignment, and VO methods use Sim(3) alignment. The corr. and mag. denote the corridor and magistrale sequences. S, M, and I denote a stereo camera, a monocular camera, and an IMU. X denotes failure, and --- marks averages that include a failed sequence.}
  \label{tab:tumvi-test}
  \footnotesize
  \begin{tabular}{lc|ccccccccc}
    \toprule
    Method & Sensor & corr.2 & corr.4 & mag.2 & mag.4 & mag.6 & room2 & room4 & room6 & Avg. \\
    \midrule
    ROVIO~\cite{bloesch2015robust}       & S+I & 0.75  & 0.13  & 13.43 & 39.73 & X     & 0.33  & 0.09  & 0.05  & --- \\
    VINS-Mono~\cite{qin2018vins}         & M+I & 0.95  & 0.25  & 3.11  & 5.12  & 2.29  & 0.07  & 0.04  & 0.08  & 1.49 \\
    OKVIS~\cite{leutenegger2013keyframe} & S+I & 0.47  & 0.26  & 2.73  & 0.77  & 3.91  & 0.11  & 0.03  & 0.04  & 1.04 \\
    DM-VIO~\cite{Stumberg2022DMVIODelayed}& M+I & 0.47  & 0.13  & 2.24  & 1.02  & 1.19  & 0.13  & 0.04  & 0.02  & 0.66 \\
    \midrule
    DPVO~\cite{teed2023deep}             & M   & 9.31  & 2.98  & 3.72  & 5.35  & 4.37  & 0.63  & 0.28  & 0.14  & 3.35 \\
    Ours (real-valued)                   & M+I & 0.66  & 1.76  & 7.27  & 2.05  & 2.89  & 0.21  & 0.05  & 0.04  & 1.87 \\
    Ours (naive 1-bit)                   & M+I & 1.16  & 1.60  & 5.83  & 6.90  & 6.61  & 0.27  & 0.05  & 0.56  & 2.87 \\
    Ours (1-bit, noisy)                   & M+I & 0.58  & 2.29  & 3.30  & 2.89  & 4.07  & 0.12  & 0.09  & 0.10  & 1.68 \\
    \textbf{Ours (1-bit)}                & M+I & 0.38  & 1.85  & 6.73  & 0.36  & 3.26  & 0.10  & 0.06  & 0.07  & 1.60 \\
    \bottomrule
  \end{tabular}
\end{table*}

\textbf{Results on Oxford Spires Dataset}.
In Table~\ref{tab:oxford-test}, the naive 1-bit version has an average error of 12.31~m, 3.7 times that of the real-valued version. PokeVIO has lower errors than the naive 1-bit version on all six sequences and a 40\% lower average error. Among the learning-based methods, the real-valued version of PokeVIO has the lowest average error. Although PokeVIO has a higher average error than the real-valued methods, binarization adds 55\% less error than in the naive 1-bit version. These results show that PokeVIO effectively reduces the accuracy loss caused by binarization in large-scale indoor and outdoor environments.
\begin{table*}[t]
  \centering
  \caption{RMSE of the ATE (m) on the Oxford Spires test sequences. VIO methods use SE(3) alignment, and VO methods use Sim(3) alignment. M and I denote a monocular camera and an IMU.}
  \label{tab:oxford-test}
  \footnotesize
  \begin{tabular}{lc|ccccccc}
    \toprule
    \multirow{2}{*}{Method} & \multirow{2}{*}{Sensor} & Keble & Observatory & Blenheim & Christ & Christ & Bodleian & \multirow{2}{*}{Avg.} \\
                            &                         & College 05 & Quarter 01 & Palace 02 & Church 03 & Church 05 & Library 02 & \\
    \midrule
    VINS-Mono~\cite{qin2018vins}         & M+I & 3.99 & 1.97 & 2.02 & 0.67 & 3.73 & 6.74 & 3.19 \\
    ORB-SLAM3~\cite{campos2021orb}       & M+I & 1.74 & 1.83 & 1.16 & 0.22 & 2.81 & 9.20 & 2.83 \\
    \midrule
    DPVO~\cite{teed2023deep}             & M   & 6.12 & 0.81 & 3.47 & 0.38 & 7.23 & 5.30 & 3.88 \\
    Ours (real-valued)                   & M+I & 3.35 & 6.34 & 2.36 & 0.42 & 2.13 & 5.65 & 3.37 \\
    Ours (naive 1-bit)                   & M+I & 3.52 & 13.11& 26.35& 0.74 & 1.67 & 28.51& 12.31 \\
    Ours (1-bit, noisy)                   & M+I & 2.83 & 10.68& 9.78 & 0.85 & 1.58 & 21.11& 7.81 \\
    \textbf{Ours (1-bit)}                & M+I & 2.73 & 10.92& 8.64 & 0.61 & 1.57 & 19.63& 7.35 \\
    \bottomrule
  \end{tabular}
\end{table*}

\textbf{Results on UZH-FPV Dataset}.
Under aggressive flight (Table~\ref{tab:uzhfpv-test}), the traditional VIO methods DM-VIO, ORB-SLAM3, and VINS-Fusion fail on 9, 7, and 4 of the 10 sequences, respectively. The learning-based VO methods complete all sequences, but DROID-VO and DROID-SLAM have average errors of 3.11\,m and 2.87\,m. PokeVIO also completes all ten sequences, and its average error of 1.26\,m is 9\% lower than that of the real-valued DPVO, which uses $\mathrm{Sim}(3)$ alignment. Compared with the naive 1-bit version, PokeVIO reduces the average error by 11\%. The real-valued version of PokeVIO achieves the lowest average error, 1.02\,m, and binarization adds 38\% less error in PokeVIO than in the naive 1-bit version. These results show that PokeVIO remains robust under aggressive motion despite its 1-bit visual front-end.
\begin{table*}[t]
  \centering
  \caption{RMSE of the ATE (m) on the UZH-FPV test sequences. VIO methods use SE(3) alignment, and VO methods use Sim(3) alignment. M and I denote a monocular camera and an IMU. X denotes failure, and --- marks averages that include a failed sequence. Methods marked with (*) use global optimization.}
  \label{tab:uzhfpv-test}
  \footnotesize
  \setlength{\tabcolsep}{8pt}
  \begin{tabular}{lc|ccccccccccc}
    \toprule
    \multirow{2}{*}{Method} & \multirow{2}{*}{Sensor} & \multicolumn{3}{c}{Indoor forward} & \multicolumn{3}{c}{Indoor 45$^\circ$} & \multicolumn{3}{c}{Outdoor forward} & Outdoor 45$^\circ$ & \multirow{2}{*}{Avg.} \\
    \cmidrule(lr){3-5} \cmidrule(lr){6-8} \cmidrule(lr){9-11} \cmidrule(lr){12-12}
                                      &     & 3 & 6 & 7 & 2 & 9 & 14 & 1 & 3 & 5 & 1 & \\
    \midrule
    DM-VIO~\cite{Stumberg2022DMVIODelayed}&M+I& 1.47& X   & X    & X    & X    & X    & X    & X    & X    & X    & ---  \\
    ORB-SLAM3~\cite{campos2021orb}    & M+I & X    & 0.39 & 0.24 & X    & X    & X    & X    & X    & 1.06 & X    & ---  \\
    VINS-Fusion~\cite{qin2025general} & M+I & 0.68 & X    & 0.59 & 17.0 & X    & 0.44 & 2.43 & 1.34 & X    & X    & ---  \\
    
    \midrule
    DROID-VO~\cite{teed2021droid}     & M   & 1.55 & 1.32 & 5.11 & 1.09 & 0.90 & 5.27 & 3.23 & 8.47 & 2.28 & 1.91 & 3.11 \\
    DROID-SLAM*~\cite{teed2021droid}  & M   & 0.79 & 0.43 & 5.11 & 0.06 & 0.15 & 5.26 & 4.29 & 8.35 & 2.34 & 1.91 & 2.87 \\
    DPVO~\cite{teed2023deep}          & M   & 0.40 & 0.41 & 0.63 & 1.06 & 0.81 & 2.79 & 1.04 & 3.94 & 0.99 & 1.69 & 1.38 \\
    Ours (real-valued)                & M+I & 0.69 & 1.01 & 0.29 & 1.38 & 0.99 & 1.39 & 1.19 & 2.48 & 0.28 & 0.52 & 1.02 \\
    Ours (naive 1-bit)                & M+I & 0.81 & 2.16 & 0.43 & 1.28 & 0.63 & 2.23 & 1.99 & 3.56 & 0.50 & 0.54 & 1.41 \\
    Ours (1-bit, noisy)               & M+I & 3.96 & 2.65 & 0.60 & 1.05 & 0.64 & 1.41 & 1.01 & 2.23 & 2.21 & 0.63 & 1.64 \\
    \textbf{Ours (1-bit)}             & M+I & 0.78 & 0.88 & 0.36 & 1.33 & 0.63 & 2.14 & 1.91 & 3.40 & 0.59 & 0.55 & 1.26 \\
    \bottomrule
  \end{tabular}
\end{table*}

\leavevmode\phantomsection\label{sec:noisy}\textbf{Training with Noisy Labels}.
The 1-bit visual front-end is trained only on synthetic TartanAir and is used unchanged on all real datasets, but the IMU network and the calibration head are trained separately for each dataset (Section~\ref{sec:impl}). To adapt them to a new environment without ground truth, we also train the IMU network with noisy labels generated from the pretrained real-valued DPVO and the raw IMU measurements, and then train the calibration head with this IMU network. We first estimate the metric scale and the gravity direction of the monocular DPVO trajectory by visual-inertial alignment~\cite{qin2018vins}.
We then jointly fit the visual poses and the inertial measurements to obtain position, orientation, and velocity labels at every raw IMU timestamp, and discard segments in which the visual trajectory and the integrated IMU measurements disagree in displacement or rotation beyond a threshold.
As shown in Tables~\ref{tab:euroc-test}--\ref{tab:uzhfpv-test}, PokeVIO trained with these noisy labels completes all test sequences of EuRoC, TUM-VI, Oxford Spires, and UZH-FPV, with average errors of 0.17\,m, 1.68\,m, 7.81\,m, and 1.64\,m, compared with 0.13\,m, 1.60\,m, 7.35\,m, and 1.26\,m when trained with the ground truth.
On TUM-VI and Oxford Spires, its average error is still 41\% and 37\% lower than that of the naive 1-bit version.
We also train PokeVIO in this way on our platform (Section~\ref{sec:eff-runtime}) with only 5 minutes of data, and Fig.~\ref{fig:platform}(b) shows its trajectory on a self-collected outdoor sequence.

\textbf{Results on TartanAir Dataset}.
Table~\ref{tab:tartanair-test} reports the results on the test split of the ECCV 2020 SLAM competition. Since the monocular track provides only images, we evaluate the VO version of PokeVIO.
Traditional methods, including those with global optimization, produce large average errors. For example, ORB-SLAM3 and COLMAP both have average errors above 12\,m, while DSO fails on one sequence. In contrast, the real-valued learning-based methods achieve average errors below 0.6\,m, while the naive 1-bit version has an average error of 0.89\,m.
PokeVIO achieves lower errors than the naive 1-bit version on all 16 sequences and reduces the average error by 56\%. Despite its 1-bit visual front-end, PokeVIO also reduces the average error by 33\% compared with DROID-VO. 
\begin{table*}[t]
  \centering
  \caption{RMSE of the ATE (m) on the TartanAir test split of the ECCV 2020 SLAM competition. All methods use only monocular images and Sim(3) alignment. For our method, we evaluate the VO version. ME and MH denote the easy and hard sequences. X denotes failure, and --- marks averages that include a failed sequence. Methods marked with (*) use global optimization/loop closure.}
  \label{tab:tartanair-test}
  \footnotesize
  \setlength{\tabcolsep}{3pt}
  \begin{tabular}{l|ccccccccccccccccc}
    \toprule
    \multirow{2}{*}{Method} & \multicolumn{8}{c}{ME} & \multicolumn{8}{c}{MH} & \multirow{2}{*}{Avg.} \\
    \cmidrule(lr){2-9} \cmidrule(lr){10-17}
                                    & 000 & 001 & 002 & 003 & 004 & 005 & 006 & 007 & 000 & 001 & 002 & 003 & 004 & 005 & 006 & 007 & \\
    \midrule
    ORB-SLAM3*~\cite{campos2021orb} & 13.61 & 16.86 & 20.57 & 16.00 & 22.27 & 9.28 & 21.61 & 7.74 & 15.44 & 2.92 & 13.51 & 8.18 & 2.59  & 21.91 & 11.70 & 25.88 & 14.38 \\
    COLMAP*~\cite{schonberger2016structure} & 15.20 & 5.58 & 10.86 & 3.93 & 2.62 & 14.78 & 7.00 & 18.47 & 12.26 & 13.45 & 13.45 & 20.95 & 24.97  & 16.79 & 7.01 & 7.97 & 12.21 \\
    DSO~\cite{Engel2017DirectSO}    & 9.65 & 3.84 & 12.20 & 8.17 & 9.27 & 2.94 & 8.15 & 5.43 & 9.92 & 0.35 & 7.96 & 3.46 & X  & 12.58 & 8.42 & 7.50 & --- \\
    \midrule
    DROID-VO~\cite{teed2021droid}   & 0.22 & 0.15 & 0.24  & 1.27 & 1.04 & 0.14 & 1.32 & 0.77 & 0.32 & 0.13 & 0.08 & 0.09 & 1.52 & 0.69  & 0.39 & 0.97 & 0.58 \\
    DROID-SLAM*~\cite{teed2021droid} & 0.17 & 0.06 & 0.36  & 0.87 & 1.14 & 0.13 & 1.13 & 0.06 & 0.08 & 0.05 & 0.04 & 0.02 & 0.01 & 0.68  & 0.30 & 0.07 & 0.33 \\
    DPVO~\cite{teed2023deep}        & 0.16 & 0.11 & 0.11  & 0.66 & 0.31 & 0.14 & 0.30 & 0.13 & 0.21 & 0.04 & 0.04 & 0.08 & 0.58 & 0.17  & 0.11 & 0.15 & 0.21 \\
    Ours (naive 1-bit)              & 0.53 & 0.52 & 1.97  & 1.31 & 0.60 & 0.27 & 0.89 & 0.33 & 2.83 & 0.27 & 0.15 & 0.31 & 2.09 & 1.50  & 0.24 & 0.42 & 0.89 \\
    \textbf{Ours (1-bit)}           & 0.20 & 0.15 & 0.23  & 0.59 & 0.57 & 0.19 & 0.36 & 0.09 & 1.46 & 0.08 & 0.07 & 0.15 & 0.74 & 0.98  & 0.12 & 0.29 & 0.39 \\
    \bottomrule
  \end{tabular}
\end{table*}

\textbf{Visualization}.
\begin{figure*}[t]
  \centering
  \includegraphics[width=7in, keepaspectratio]{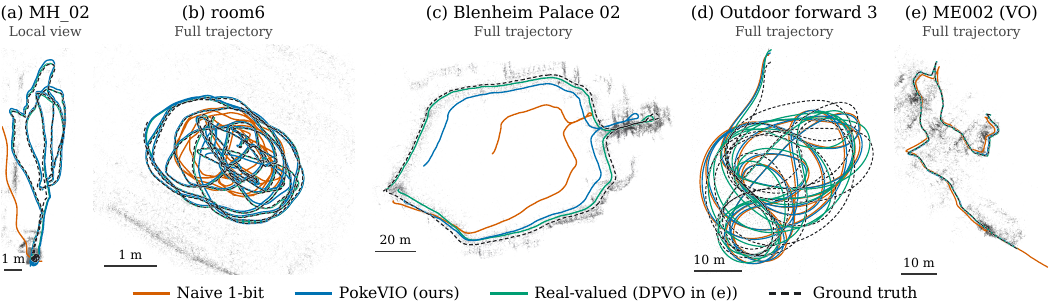}
\caption{Trajectories on (a) EuRoC MH\_02, (b) TUM-VI room6, (c) Oxford Spires Blenheim Palace 02, (d) UZH-FPV Outdoor forward 3, and (e) TartanAir ME002. Panels (a)-(d) compare the real-valued version, the naive 1-bit version, and PokeVIO under $\mathrm{SE}(3)$ alignment. Panel (e) shows the VO versions of the naive 1-bit baseline and PokeVIO, together with DPVO, under $\mathrm{Sim}(3)$ alignment. Gray points show the sparse map of the real-valued method in each panel under the same alignment. On MH\_02, we only translate the failed naive trajectory to start at the ground truth and clip it to the plot area for readability.}
  \label{img: trajectory}
\end{figure*}
Fig.~\ref{img: trajectory} shows the estimated trajectories on MH\_02, room6, Blenheim Palace 02, Outdoor forward 3, and ME002. PokeVIO outperforms the naive 1-bit version and stays much closer to the ground truth on all five sequences. The naive 1-bit version drifts severely and even fails on MH\_02. On the four VIO sequences, this improvement mainly comes from the confidence calibration head. PokeHRB and first-stage supervision improve visual correspondences and further reduce drift. The VO result on ME002 shows this effect alone, because the VO version has no calibration head.

\subsection{Ablation Studies}
\label{sec:ablation}

We study PokeHRB, information retention across recurrent iterations, the confidence calibration head, BA uncertainty, and two-stage training.
For visual-front-end ablations, we use TartanAir; for VIO component ablations, we use EuRoC.
Unless otherwise stated, the settings follow Section~\ref{sec:impl}.

\textbf{Accuracy of PokeHRB}.
The baseline block keeps only the local real-valued bypass around each binary convolution. Based on the baseline, we add the components of PokeHRB in Fig.~\ref{img: pokehrb} one at a time: the local scales $\boldsymbol{\gamma}_1$ and $\boldsymbol{\gamma}_2$, the block-level bypass, and the block-level scale $\boldsymbol{\gamma}_b$.
All models are trained from random initialization with the task loss only, i.e., $\mathcal{L}_{\mathrm{task}}$ in~\eqref{eq:aux_total}, and compared at 240k steps by the average ATE over the 16 TartanAir sequences after $\mathrm{Sim}(3)$ alignment. As shown in Table~\ref{tab:ablation-pokehrb}, the local scales reduce the average ATE from 0.89\,m to 0.67\,m. Adding the parameter-free block-level bypass further reduces it to 0.55\,m. The block-level scale then brings it down to 0.46\,m. In total, PokeHRB adds only 1,152 parameters, yet it reduces the average ATE by 48\%. This shows that each component contributes to the accuracy, and that together they effectively compensate for the information loss caused by binarization.

\begin{table}[t]
  \centering
  \caption{Component ablation of PokeHRB on TartanAir. Components are added one at a time. All models are trained from random initialization with the task loss only.}
  \label{tab:ablation-pokehrb}
  \footnotesize
  \setlength{\tabcolsep}{3.5pt}
  \begin{tabular}{lcc}
    \toprule
    Block & Additional params & ATE (m) $\downarrow$ \\
    \midrule
    Baseline                        & 0     & 0.89 \\
    $+$ Local scales                & 768   & 0.67 \\
    $+$ Block-level bypass          & 768   & 0.55 \\
    $+$ Block-level scale (PokeHRB) & 1,152 & 0.46 \\
    \bottomrule
  \end{tabular}
\end{table}

\textbf{Cost of scaling bypasses}.
Recall from~\eqref{eq:pokehrb} that PokeHRB weights its two local bypasses and its block-level bypass with the learnable channel scales $\boldsymbol{\gamma}_1$, $\boldsymbol{\gamma}_2$, and $\boldsymbol{\gamma}_b$. These scales do not depend on the input.
A common alternative generates gates from input statistics, such as the DACA operator in BRVE~\cite{Zhang2024BinarizedLR}.
DACA computes the per-channel spatial mean, mean absolute value, and standard deviation, and maps them to gains with a 1-D convolution and a sigmoid.
We replace all 24 channel scales in the encoders with DACA (statistical gating), or only the 16 local scales (hybrid).
The original FP32 DPVO encoders serve as the reference.
All binary variants use the same bitwise convolutions and differ only in the scaling bypass.
We measure the per-frame latency of the matching-feature and context encoders on an NVIDIA RTX PRO 6000 GPU.
The inputs are 512 images at $640\times480$ resolution sampled from the 16 TartanAir sequences. We report the mean of seven rounds of CUDA Graph timing.

\begin{table}[t]
  \centering
  \caption{Cost of different scaling bypasses in the binary encoders. }
  \label{tab:ablation-scaling}
  \footnotesize
  \setlength{\tabcolsep}{3.5pt}
  \begin{tabular}{@{}lrrrr@{}}
    \toprule
    Configuration & Params & Ops (M) & Latency (ms) & Speedup \\
    \midrule
    FP32 encoders & --- & --- & 1.42 & 1.00 \\
    \midrule
    \multicolumn{5}{@{}l}{\textit{1-bit encoders}} \\
    No scaling             & 0     & 0.0   & 1.13 & 1.26 \\
    Channel scaling (ours) & 1,152 & 44.2  & 1.20 & 1.18 \\
    Hybrid                 & 528   & 221.2 & 1.75 & 0.81 \\
    Statistical gating     & 216   & 309.7 & 2.03 & 0.70 \\
    \bottomrule
  \end{tabular}
\end{table}

As shown in Table~\ref{tab:ablation-scaling}, statistical gating has fewer parameters than channel scaling, but it requires about seven times as many arithmetic operations, plus 44.2\,M absolute-value operations.
These statistics are computed on real-valued features and cannot benefit from bitwise acceleration.
Replacing channel scaling with statistical gating adds 0.83\,ms of latency.
This exceeds the 0.22\,ms that the binary encoders with channel scaling save over FP32, so the encoders become 43\% slower than FP32.
Even replacing only the 16 local scales makes the encoders 23\% slower than FP32.
In contrast, PokeHRB retains a $1.18\times$ speedup.
This shows that input-dependent statistics can become the bottleneck of binary encoders, whereas the channel scales of PokeHRB add little cost.

\textbf{Recurrent Information Retention}.
We repeat the analysis of Fig.~\ref{img: tartanairkp} with Quantifying Knowledge Points~\cite{cheng2020explaining,zhang2022quantifying} on the same input for FP32, naive 1-bit, and the 1-bit front-end of PokeVIO, at recurrent iterations 1, 6, and 12.
For the $15\times20$ entropy maps, we report the fraction of pixel blocks in the information-retention regions shared between two iterations and the Pearson correlation coefficient~\cite{bylinskii2018different} between each 1-bit map and the FP32 map at the same iteration.

\begin{figure}[t]
  \centering
  \includegraphics[width=\columnwidth]{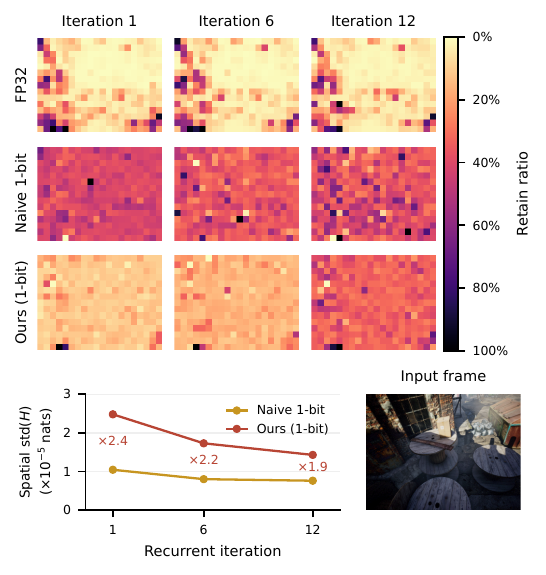}  
  \caption{Entropy maps of FP32, naive 1-bit, and PokeVIO at recurrent iterations 1, 6, and 12, each min-max normalized, on the same input as Fig.~\ref{img: tartanairkp}; darker pixel blocks have lower entropy and retain more information. Bottom: spatial standard deviation of the entropy of the two 1-bit models (labels give the ratio of PokeVIO to naive 1-bit) and the input frame. Compared with naive 1-bit, PokeVIO keeps its information-retention regions more consistent across iterations and closer to those of FP32 (Table~\ref{tab:ablation-retention-three}).}
  \label{img: retention}
\end{figure}

As shown in Table~\ref{tab:ablation-retention-three}, PokeVIO keeps its information-retention regions more stable than naive 1-bit, raising the overlap from 32.0\% to 49.3\% between iterations 1 and 6 and from 34.0\% to 46.0\% between iterations 6 and 12.
The entropy maps of PokeVIO are also more strongly correlated with those of FP32 at every iteration (Pearson 0.38-0.53 versus 0.18-0.25).
Without normalization (Fig.~\ref{img: retention}, bottom left), the spatial variation of entropy of PokeVIO is 1.9-2.4$\times$ that of naive 1-bit, although both remain far below FP32.
Thus, PokeVIO narrows the gap to FP32 in the stability and spatial pattern of its information-retention regions.

\begin{table}[t]
  \centering
  \caption{Stability of information-retention regions (A) and similarity to FP32 (B) on one TartanAir image .}
  \label{tab:ablation-retention-three}
  \footnotesize
  \setlength{\tabcolsep}{2pt}
  \begin{tabular*}{0.96\columnwidth}{@{\extracolsep{\fill}}lccc}
    \toprule
    \multicolumn{4}{@{}l}{\rlap{\textit{A. Cross-iteration overlap of information-retention regions (\%) $\uparrow$}}} \\
    Model & $1\!\leftrightarrow\!6$ & $1\!\leftrightarrow\!12$ & $6\!\leftrightarrow\!12$ \\
    \midrule
    FP32 & 82.7 & 66.7 & 70.7 \\
    Naive 1-bit & 32.0 & 38.7 & 34.0 \\
    Ours (1-bit) & 49.3 & 40.0 & 46.0 \\
    \midrule
    \multicolumn{4}{@{}l}{\rlap{\textit{B. Same-iteration Pearson correlation with FP32\ \ \ \ \ \ \ \ \ \ \ \ \ \ \ \ \ $\uparrow$}}} \\
    Model & Iter. 1 & Iter. 6 & Iter. 12 \\
    \midrule
    Naive 1-bit & 0.22 & 0.18 & 0.25 \\
    Ours (1-bit) & 0.53 & 0.48 & 0.38 \\
    \bottomrule
  \end{tabular*}
\end{table}

\begin{table}[t]
  \centering
  \caption{Ablation of the VIO components on EuRoC. We report the ATE (m) after $\mathrm{SE}(3)$ alignment. All groups report the median of five runs. X denotes failure, and --- marks averages that include a failed sequence.}
  \label{tab:euroc-ablation}
  \footnotesize
  \setlength{\tabcolsep}{3pt}
  \begin{tabular}{lcccccc}
    \toprule
    Configuration & MH02 & MH04 & V101 & V103 & V202 & Avg. \\
    \midrule
    \multicolumn{7}{l}{\textit{A. Confidence Calibration head}} \\
    w/o conf. calibration & X    & 0.26 & 0.05 & 0.11 & 0.13 & --- \\
    fixed adjustment      & 0.90 & 0.34 & 0.11 & 1.46 & 0.06 & 0.57 \\
    w/ conf. calibration  & 0.24 & 0.19 & 0.06 & 0.09 & 0.09 & 0.13 \\
    \midrule
    \multicolumn{7}{l}{\textit{B. Head inputs}} \\
    Visual only     & X     & 0.24 & 0.07 & 0.10 & 0.11 & --- \\
    Visual + IMU    & 0.24 & 0.19 & 0.06 & 0.09 & 0.09 & 0.13 \\
    \midrule
    \multicolumn{7}{l}{\textit{C. First-stage supervision}} \\
    Task loss only  & 0.24 & 0.35 & 0.07 & 0.09 & 0.08 & 0.17 \\
    $+$ $\mathcal{L}_{\mathrm{match}} \ \& \ \mathcal{L}_{\mathrm{BA}}$ & 0.24 & 0.19 & 0.06 & 0.09 & 0.09 & 0.13 \\
    \bottomrule
  \end{tabular}
\end{table}

\begin{figure}[t]
  \centering
  \includegraphics[width=3.5in, keepaspectratio]{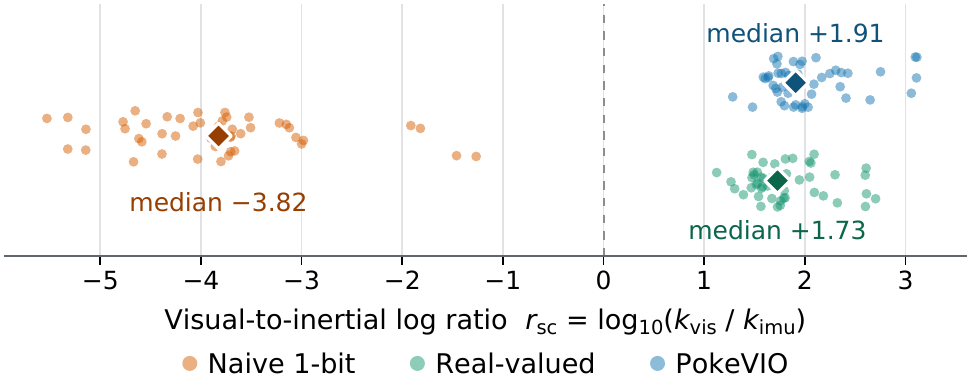}
  \caption{Base-10 log-ratio $r_{\mathrm{sc}}$ of the visual to the inertial scale-constraint strength in~\eqref{eq:strength} on EuRoC MH\_02 for the naive 1-bit and real-valued versions and PokeVIO. Each point is one BA window; diamonds mark medians.}
  \label{img: rsc}
\end{figure}

\textbf{Confidence Calibration Head}.
With the IMU and binary visual front-ends fixed, Group A in Table~\ref{tab:euroc-ablation} compares the system without the confidence calibration head, with a fixed adjustment, and with the head.
Without the head, the system fails on MH\_02. With the head, it completes all five sequences with an average error of 0.13\,m and reduces the average error on the four sequences other than MH\_02 by 21\%.
The fixed adjustment replaces the head with one constant weight between the visual and inertial terms in~\eqref{vi_obj}, shared by all windows and sequences and selected by a grid search on training sequences. It also completes all five sequences, but with an average error of 0.57\,m, higher errors than the head on four of them, and higher errors than the system without calibration on three of the four sequences other than MH\_02.
By adjusting the visual confidence of each window with the gain $\alpha_t$ in~\eqref{eq:calib_shared_gain}, the head prevents the instability caused by the binary front-end.
Fig.~\ref{img: rsc} compares the log ratio $r_{\mathrm{sc}}$ in~\eqref{eq:strength} of the naive 1-bit version, PokeVIO, and the real-valued version on MH\_02. The naive 1-bit version has a negative median, whereas PokeVIO has a positive median close to that of the real-valued version. Thus, as in the real-valued version, PokeVIO's visual constraints react more strongly to the scale change than its inertial ones.

\textbf{Inertial Cues}.
Group B in Table~\ref{tab:euroc-ablation} compares two inputs to the calibration head (Section~\ref{sec:calib-head}, Fig.~\ref{img: head}): only the visual metadata $\mathbf{c}_e^{\mathrm{vis}}$, and the full feature vector $\mathbf{c}_e$, which also contains the inertial metadata $\mathbf{c}_e^{\mathrm{imu}}$.
The two heads use the same hidden width, training loss $\mathcal{L}_{\mathrm{cal}}$, and training windows.
With the visual metadata only, the system fails on MH\_02, so it has no valid average error.
With the inertial cues added, the system completes all five sequences with an average error of 0.13\,m.
This indicates that the benefit of the inertial cues appears in the joint visual-inertial optimization.

\begin{figure}[t]
  \centering
  \includegraphics[width=3.3in]{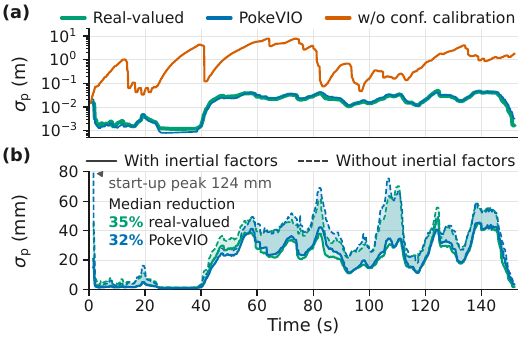}
  \caption{Position standard deviation $\sigma_{\mathrm p}$ of the newest keyframe in BA on EuRoC MH\_02. (a) Real-valued version, 1-bit VIO w/o conf. calibration, and PokeVIO. (b) Real-valued version and PokeVIO with and without the inertial factors at the same states. Curves are 15-frame running medians.}
  \label{img: unc}
\end{figure}

\textbf{BA Uncertainty}.
To show how the calibration head keeps BA well constrained, we compare the position standard deviation $\sigma_{\mathrm p}$ of the newest keyframe, computed from the inverse of the GN Hessian of the cost function in~\eqref{vi_obj} at the end of each BA update; a smaller $\sigma_{\mathrm p}$ means that the window constrains the position more tightly.
Without the calibration head (w/o calibration in Table~\ref{tab:euroc-ablation}), BA pushes 76\% of the patches to depths of 1\,km or more, compared with 0.2\% for PokeVIO and 0.1\% for the real-valued version, and such distant patches hardly constrain the translation or the scale.
Its median $\sigma_{\mathrm p}$ therefore reaches 0.87\,m, 39 times that of PokeVIO (0.022\,m), which stays close to the real-valued version (0.021\,m), as shown in Fig.~\ref{img: unc}(a).
The inertial factors lower $\sigma_{\mathrm p}$ by a median of 32\% for PokeVIO and 35\% for the real-valued version (Fig.~\ref{img: unc}(b)), so the adjusted 1-bit system relies on the IMU about as much as the real-valued one. As an additional finding, the inertial factors lower $\sigma_{\mathrm p}$ in every window of MH\_02 by at least 7\%, and the reduction does not shrink where $\sigma_{\mathrm p}$ peaks, so they also cut its highest values.
The tightly coupled IMU thus consistently reduces the uncertainty of the BA position estimate, with both real-valued and 1-bit visual front-ends.

\textbf{Two-Stage Training}.
For the first stage, we compare four supervision settings on TartanAir: the task loss only, adding match-location distillation with $\mathcal{L}_{\mathrm{match}}$ in~\eqref{eq:aux_target}, adding BA-displacement distillation with $\mathcal{L}_{\mathrm{BA}}$ in~\eqref{eq:aux_field}, and adding both.
All four variants use the binary network with PokeHRB and are trained for 240k steps.
The task-loss-only variant is the same as the full PokeHRB model in Table~\ref{tab:ablation-pokehrb}.
The three variants with auxiliary losses share the same gradient-norm budget (Section~\ref{sec:impl}).
We evaluate the final weights of each variant and report the median of five runs on each sequence.
As shown in Table~\ref{tab:ablation-distill}, adding both distillation losses gives the lowest average ATE.
This shows that the two distillation losses complement each other.
\begin{table}[t]
  \centering
  \caption{Ablation of the first-stage auxiliary supervision on TartanAir (240k training steps, median of five runs).}
  \label{tab:ablation-distill}
  \footnotesize
  \begin{tabular}{lc}
    \toprule
    Supervision & ATE (m) $\downarrow$ \\
    \midrule
    Task loss only                 & 0.46 \\
    $+$ match-location distillation           & 0.42 \\
    $+$ BA-displacement distillation & 0.44 \\
    \textbf{$+$ Both (ours)}       & 0.39 \\
    \bottomrule
  \end{tabular}
\end{table}
Group C of Table~\ref{tab:euroc-ablation} compares two visual front-ends on EuRoC, one trained with the task loss only and the other with both distillation losses, each with its own calibration head trained as in the second stage. Using both distillation losses reduces the average ATE by 24\%.

\textbf{Validation of the Gradient Analysis}.
We measure the terms of~\eqref{eq:poke_aux_theory_3} at five checkpoints (20k, 60k, 120k, 180k, and 240k steps) of the model trained with both distillation losses to check whether~\eqref{eq:poke_aux_theory_cond} holds. At each checkpoint, we fix the network parameters and use $\lambda_{\mathrm{match}}$ and $\lambda_{\mathrm{BA}}$ given by the gradient-norm budget. We estimate the means of $\mathbf h_0$ and $\mathbf a$ and the traces of their covariances and cross-covariance from 128 training samples, and the reference gradient $\mathbf h^*$ from another 128 disjoint samples.
The smoothed task loss replaces the sign functions of both activations and weights with $\tanh(\cdot/0.5)$, i.e., uses a temperature of 0.5, so that the slope of this $\tanh$ at zero equals the surrogate derivative of the activations in~\eqref{eq:surrogate-gradient} at zero.
All inner products and variances use unbiased estimators over the 3.44M parameters of $\boldsymbol\theta_{\mathrm{vis}}$.

Table~\ref{tab:ablation-gradient} reports the results.
The mean auxiliary gradient $\mathbb E[\mathbf a]$ has a positive cosine with the STE bias $\mathbf h^*-\mathbb E[\mathbf h_0]$ at every checkpoint.
The cosine rises from 0.11 at 20k steps to 0.64 at 240k steps.
From 60k steps onward, the auxiliary gradient reduces the mean squared gradient error. The reduction is negligible at 60k steps (0.02\%) and grows from 0.65\% at 120k steps to 1.59\% at 240k steps.
Equation~\eqref{eq:poke_aux_theory_cond} therefore holds at these checkpoints under the gradient-norm budget.

The error reduction mainly comes from BA-displacement distillation, which reaches 1.49\% at 240k steps.
Match-location distillation changes the error by at most 0.20\% at every checkpoint.
It slightly increases the error at 20k and 60k steps because, with $\mathbf a$ taken as the gradient of $\lambda_{\mathrm{match}}\mathcal L_{\mathrm{match}}$ only, the noise of $\mathbf a$ is positively correlated with that of $\mathbf h_0$, and the positive $\operatorname{tr}\operatorname{Cov}(\mathbf h_0,\mathbf a)$ reduces the benefit in~\eqref{eq:poke_aux_theory_cond}.
This suggests that the accuracy gain of match-location distillation in Table~\ref{tab:ablation-distill} comes mainly from its constraint on predicted match location, whereas BA-displacement distillation also corrects the STE bias.
The two distillation losses therefore work through different routes, which agrees with the lowest average ATE of their combination in Table~\ref{tab:ablation-distill}.

\begin{table}[t]
  \centering
  \caption{Relative change of the mean squared gradient error in~\eqref{eq:poke_aux_theory_3} after adding $\mathbf a$ to $\mathbf h_0$ at first-stage results, with $\mathbf a$ from $\mathcal L_{\mathrm{match}}$, $\mathcal L_{\mathrm{BA}}$, or both. Negative values indicate a reduction. The cosine is between $\mathbb E[\mathbf a]$ of both losses and the STE bias $\mathbf h^*-\mathbb E[\mathbf h_0]$.}
  \label{tab:ablation-gradient}
  \footnotesize
  \setlength{\tabcolsep}{8pt}
  \begin{tabular}{lcccc}
    \toprule
    \multirow{2}{*}{Step} & \multicolumn{3}{c}{Gradient error change (\%)} & \multirow{2}{*}{Cosine} \\
    \cmidrule(lr){2-4}
         & $\mathcal L_{\mathrm{match}}$ & $\mathcal L_{\mathrm{BA}}$ & Both  \\
    \midrule
    20k  & $+0.11$ & $+0.21$ & $+0.33$ & 0.11  \\
    60k  & $+0.20$ & $-0.25$ & $-0.02$ & 0.16 \\
    120k & $-0.07$ & $-0.59$ & $-0.65$ & 0.45 \\
    180k & $-0.15$ & $-0.67$ & $-0.81$ & 0.48  \\
    240k & $-0.11$  & $-1.49$ & $-1.59$ & 0.64  \\
    \bottomrule
  \end{tabular}
\end{table}

\subsection{Model Complexity and Deployment Analysis}
\label{sec:efficiency}

Efficiency is crucial for robotic applications. We evaluate it at three levels. We first analyze the model complexity of PokeVIO. Then we test whether PokeVIO runs in real time, which we define as above 10\,Hz, on an NVIDIA Jetson AGX Orin. Finally, we isolate the speedup from binarization on a desktop computer with an Intel i7-14700KF CPU and an NVIDIA RTX PRO 6000 GPU.

\leavevmode\phantomsection\label{sec:eff-complexity}\textbf{Model Complexity}.
In Table~\ref{tab:eff-complexity}, following~\cite{birealnet,reactnet}, we compute the real-valued equivalent parameter count as $P_{\mathrm{eq}}=P_{\mathrm{real}}+P_{\mathrm{binary}}/32$ and the equivalent operation count as $O_{\mathrm{eq}}=O_{\mathrm{real}}+O_{\mathrm{binary}}/64$, where $P_{\mathrm{real}}$ and $P_{\mathrm{binary}}$ are the numbers of real-valued and 1-bit parameters, and $O_{\mathrm{real}}$ and $O_{\mathrm{binary}}$ are the numbers of real-valued and binary operations (FLOPs and BOPs in~\cite{birealnet,reactnet}). We count one multiply-accumulate as one operation. For visual networks, PokeVIO reduces the equivalent parameter count from 3.38\,M to 0.54\,M. It also reduces the equivalent operations from 131.66\,G to 17.86\,G. Notably, the IMU network requires only 0.016\,G operations, less than 0.1\,\% of the 17.86\,G total of PokeVIO. Including the IMU network, PokeVIO reduces the total equivalent parameters from 3.90\,M to 1.06\,M and the total equivalent operations from 131.68\,G to 17.88\,G. PokeVIO is therefore much lighter than its real-valued counterpart in both model size and computation.

\begin{table}[t]
  \centering
  \caption{Complexity of the visual networks and the IMU
  network. Parameters are reported in millions (M), and operations are reported in giga-operations (G).}
  \label{tab:eff-complexity}
  \footnotesize
  \setlength{\tabcolsep}{3pt}
  \begin{tabular}{lrrr}
    \toprule
                           & \multicolumn{2}{c}{Visual networks} &   IMU network    \\
    \cmidrule(lr){2-3}
                           & FP32 & PokeVIO &  \\
    \midrule
    Equiv. parameters (M)  & 3.38        & 0.54          & 0.52        \\
    1-bit parameters (\%) & 0           & 87.4          & 0           \\
    Real operations (G)    & 131.66      & 16.54         & 0.016       \\
    Binary operations (G)  & 0           & 83.90         & 0           \\
    Equiv. operations (G)  & 131.66      & 17.86         & 0.016       \\
    \bottomrule
  \end{tabular}
\end{table}

\begin{figure}[t]
  \centering
  \includegraphics[width=3.5in]{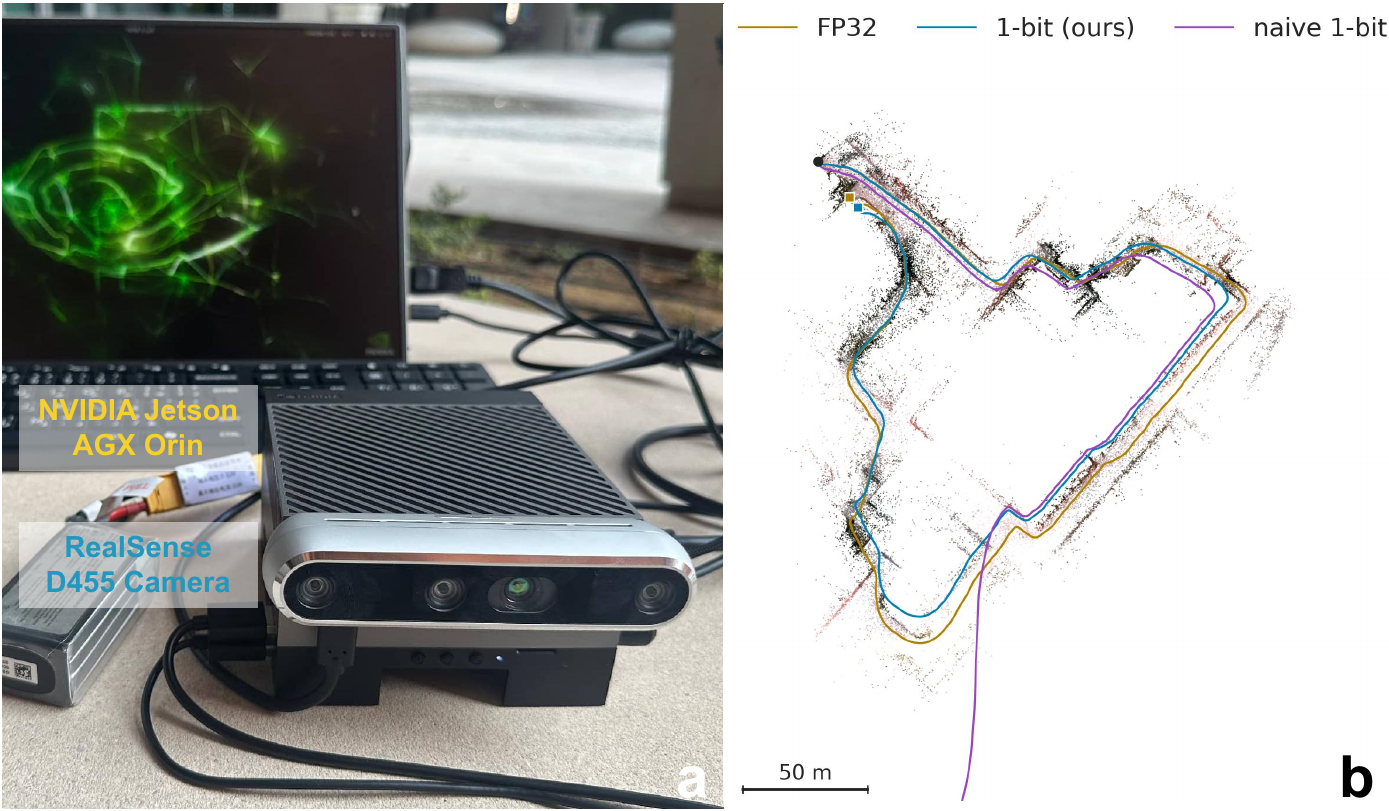}
  \caption{(a) Our platform with an Intel RealSense D455 depth camera and an NVIDIA Jetson AGX Orin. (b) Trajectories of FP32, naive 1-bit, and PokeVIO on a self-collected outdoor sequence, plotted on the sparse map of PokeVIO. The black dot marks the start point, and the squares mark the end points.}
  \label{fig:platform}
\end{figure}

\leavevmode\phantomsection\label{sec:eff-runtime}\textbf{Jetson Deployment}.
We evaluate the efficiency of PokeVIO on an NVIDIA Jetson AGX Orin, using the MH\_02 sequence of the EuRoC dataset~\cite{burri2016euroc}. The shared optimizations include GPU-based IMU factors, compiled preintegration, CUDA Graphs for both the encoders and the real-valued IMU front-end, and asynchronous data transfers. We compare PokeVIO with two real-valued baselines. The original real-valued pipeline uses the real-valued DPVO visual network and none of these optimizations. The optimized real-valued baseline keeps the real-valued visual network but uses the same optimizations as PokeVIO.
As shown in Table~\ref{tab:eff-runtime}, PokeVIO reaches 16.02\,Hz. Compared with the optimized real-valued baseline, it reduces the median latency by 2.3$\times$ and the energy per frame by 2.8$\times$; compared with the original real-valued pipeline, by 4.0$\times$ and 4.5$\times$. 
\begin{table}[t]
  \centering
  \caption{Jetson AGX Orin runtime and resource usage. The original counterpart is the unoptimized real-valued pipeline. The optimized real-valued counterpart uses the shared optimizations as in PokeVIO.}
  \label{tab:eff-runtime}
  \footnotesize
  \begin{tabular}{lrrrr}
    \toprule
    System         & Latency       & Rate                   & Energy        \\
                   & (ms)          & (Hz)                   & (J/frame)     \\
    \midrule
    Original FP32  & 251.9         & 3.97                   & 10.40         \\
    Optimized FP32 & 145.7         & 6.86                   & 6.50          \\
    PokeVIO        & 62.4 & 16.02         & 2.33 \\
    \bottomrule
  \end{tabular}
\end{table}

\begin{table}[t]
  \centering
  \caption{Matched desktop computer comparison(ms/frame).}
  \label{tab:eff-desktop}
  \footnotesize
  \setlength{\tabcolsep}{3pt}
  \begin{tabular}{lrrr}
    \toprule
    Pipeline/module & real-valued & Binary & Speedup \\
    \midrule
    Unoptimized pipeline & 51.9 & 41.8 & 1.24$\times$ \\
    + IMU factors, BA$^{a}$ & 37.6 & 25.7 & 1.46$\times$ \\
    + Correlation, data flow$^{b}$ & 32.1 & 21.7 & 1.48$\times$ \\
    \midrule
    \multicolumn{4}{l}{\emph{Modules in the final configuration}} \\
    Encoders and patch sampling & 2.26 & 1.37 & 1.65$\times$ \\
    Update operator & 14.37 & 5.36 & 2.68$\times$ \\
    Correlation & 2.86 & 2.44 & 1.17$\times$ \\
    BA including IMU factors & 4.01 & 3.99 & 1.01$\times$ \\
    Other & 5.98 & 5.97 & 1.00$\times$ \\
    \bottomrule
  \end{tabular}\\[2pt]
  {\footnotesize $^{a}$GPU IMU factors, compiled preintegration, batched pose conversion and neighbor search. $^{b}$Shared fused real-valued correlation, GPU preparation of head inputs, and update grouping without host synchronization.}
\end{table}

Timed separately, the binarized encoders and update operator take 9.3\,ms and 22.1\,ms per frame, and the confidence calibration head adds 6.4\,ms. The binary layers use custom CUDA kernels with 1-bit Tensor Core instructions.
We also record an outdoor sequence with our platform (Fig.~\ref{fig:platform}(a)), which pairs an Intel RealSense D455 depth camera with the Jetson AGX Orin. The naive 1-bit version drifts far away in its second half, while PokeVIO, trained with noisy labels (Section~\ref{sec:noisy}), stays close to the FP32 version (Fig.~\ref{fig:platform}(b)).


\leavevmode\phantomsection\label{sec:eff-desktop}\textbf{Desktop Computer Comparison}.
To further measure the speedup from binarization, we compare the real-valued and binary pipelines on the desktop computer under matched settings. Both pipelines use 96 patches and exactly six GN iterations per BA update.
As shown in Table~\ref{tab:eff-desktop}, binarization reduces the per-frame latency from 32.1\,ms to 21.7\,ms (1.48$\times$) in the final configuration. The shared optimizations raise the speedup from 1.24$\times$ to 1.48$\times$ by cutting the time spent outside the binary layers. Almost all of the 10.4\,ms saving (95\,\%) comes from the encoders and the update operator, the two binarized modules, with speedups of 1.65$\times$ and 2.68$\times$, respectively. Here the binary layers use XNOR and PopCount on CUDA cores (Fig.~\ref{img: xnorpopcount}).
Overall, binarization greatly reduces model size and computation. On an embedded platform, PokeVIO runs in real time, while its real-valued counterparts do not. On a desktop GPU, binarization alone yields a consistent 1.5$\times$ speedup. These results make our framework well suited for deployment in resource-constrained environments.

\section{Conclusion}

We first built a differentiable patch-based monocular VIO that extends the differentiable BA of DPVO to a tightly coupled visual-inertial BA with a learning-based IMU network. On top of it, we presented PokeVIO, to the best of our knowledge, the first monocular VIO framework with a 1-bit visual front-end.
Our analysis shows that naive binarization both reduces the representational capacity of the visual network and weakens the visual constraints relative to the inertial ones. PokeHRB recovers this capacity with lightweight real-valued bypasses, and the confidence calibration head restores the visual-inertial balance by adjusting the visual confidences with visual and inertial cues before each BA update. Two-stage teacher-guided training further improves both components without adding inference cost. On an NVIDIA Jetson Orin, PokeVIO runs at more than 16\,Hz, 4.0\(\times\) faster than its real-valued counterpart, with 4.5\(\times\) lower per-frame energy and 84\% smaller visual network storage. Further speedups can be expected as dedicated hardware for binary operations matures.





\bibliographystyle{IEEEtran}
\bibliography{main}

\vfill

\end{document}